\documentclass{article}

\PassOptionsToPackage{numbers, compress}{natbib}

\usepackage[main, final]{neurips_template/neurips_2026}

\usepackage[utf8]{inputenc} %
\usepackage[T1]{fontenc}    %
\usepackage{hyperref}       %
\usepackage{url}            %
\usepackage{booktabs}       %
\usepackage{etoc}           %

\usepackage{lmodern}
\usepackage{microtype}

\usepackage{amsmath}
\usepackage{amssymb}
\usepackage{amsfonts}
\usepackage{amsthm}
\usepackage{mathtools}
\usepackage{nicefrac}
\usepackage{bm}

\usepackage{comment}
\usepackage{xcolor}
\usepackage[textsize=scriptsize,color=gray!15,linecolor=gray!50,bordercolor=gray!50]{todonotes}
\usepackage[font=small]{caption}
\usepackage{subcaption}
\usepackage{wrapfig}
\usepackage{enumitem}
\usepackage{algorithm}
\usepackage{algpseudocode}
\title{Echo learning enables biologically plausible temporal credit assignment}

\author{
  Alice S.~Dauphin$^{1,2,*}$ \quad Guillaume Pourcel$^{3,*}$ \\[1em]
  $^{1}$Institute of Machine Learning and Neural Computation, Graz University of Technology, Austria \\
  $^{2}$Institute of Computer Science, University of Göttingen, Germany \\
  $^{3}$Bernoulli Institute \& CogniGron, University of Groningen, The Netherlands \\
  $^{*}$Equal contribution. \\[1em]
  \texttt{alice.dauphin@student.tugraz.at} \\
  \texttt{g.a.pourcel@rug.nl}
}

\newcommand{\state}{\mathbf{x}}         %
\newcommand{\statecomp}{x}              %
\newcommand{\mom}{\mathbf{v}}           %
\newcommand{\momcomp}{v}               %
\newcommand{\inp}{\mathbf{u}}           %
\newcommand{\inpcomp}{u}               %
\newcommand{\params}{\boldsymbol{\theta}}
\newcommand{\param}{\theta}

\newcommand{\symp}{\mathbf{J}}          %
\newcommand{\invol}{\mathbf{K}}         %
\newcommand{\readmat}{\boldsymbol{\Lambda}} %

\newcommand{\Ham}{H}
\newcommand{\act}{\rho}                 %
\newcommand{\loss}{\ell}                %
\newcommand{\Loss}{L}                   %
\newcommand{\tgt}{\mathbf{y}}           %
\newcommand{\nudging}{\epsilon}
\newcommand{\contrdispl}{\delta}        %

\newcommand{\grad}[1]{\nabla_{#1}}
\newcommand{\hel}{\Delta^{\mathrm{HEL}}}
\newcommand{\el}{\Delta^{\mathrm{EL}}}
\newcommand{\homeo}{\Delta^{\mathrm{homeo}}}
\newcommand{\adj}{\boldsymbol{\lambda}}     %

\newcommand{\JacF}{\partial_{\state}F}      %
\newcommand{\JacFe}{\partial_{\state^e}F}   %
\newcommand{\Hess}{\nabla^2}               %

\newcommand{\Wrec}{W}          %
\newcommand{\Vvel}{V}          %
\newcommand{\Binp}{B}          %
\newcommand{\bias}{\mathbf{b}} %
\newcommand{\biascomp}{b}      %

\newcommand{\dampvec}{\bm{\alpha}}      %
\newcommand{\dampveccomp}{\alpha}
\newcommand{\posdecay}{\bm{\kappa}}     %
\newcommand{\posdecaycomp}{\kappa}
\newcommand{\dev}{\eta}                 %
\newcommand{\homeocoef}{\gamma}         %

\newtheorem{theorem}{Theorem}

\theoremstyle{definition}
\newtheorem{definition}{Definition}

\newif\iffinalversion
\finalversiontrue   %
\definecolor{revgreen}{rgb}{0,0.55,0}
\definecolor{gpred}{rgb}{0.8,0,0}
\iffinalversion
  \newcommand{\revcolor}{}
  \newcommand{\addcolor}{}
  \newcommand{\gpcolor}{}
\else
  \newcommand{\revcolor}{\color{blue}}
  \newcommand{\addcolor}{\color{revgreen}}
  \newcommand{\gpcolor}{\color{gpred}}
\fi

\newcommand{\add}[1]{{\addcolor#1}}

\usepackage[normalem]{ulem}
\iffinalversion
  \newcommand{\gpdel}[1]{}
\else
  \newcommand{\gpdel}[1]{{\gpcolor\sout{#1}}}
\fi
\iffinalversion
  \newcommand{\gpnote}[1]{}
\else
  \newcommand{\gpnote}[1]{{\gpcolor\textbf{[GP: #1]}}}
\fi
\iffinalversion
  \newcommand{\gpdelm}[1]{}
\else
  \newcommand{\gpdelm}[1]{\text{\gpcolor\sout{$\displaystyle #1$}}}
\fi

\makeatletter
\newcommand{\gpbibkeys}{,}
\iffinalversion\else
  \AtBeginDocument{%
    \let\gp@lbibitem\@lbibitem
    \def\@lbibitem[#1]#2{%
      \def\gp@tmp##1,#2,##2\gp@end{\def\gp@rest{##2}}%
      \expandafter\gp@tmp\gpbibkeys,#2,\gp@end
      \ifx\gp@rest\@empty\normalcolor\else\gpcolor\fi
      \gp@lbibitem[#1]{#2}}}
\fi
\makeatother
\iffinalversion\else
  \usepackage{lineno}
  \linenumbers
  \AtBeginDocument{%
    \newcommand*\gpPatchForLineno[1]{%
      \expandafter\let\csname gpold#1\expandafter\endcsname\csname #1\endcsname
      \expandafter\let\csname gpoldend#1\expandafter\endcsname\csname end#1\endcsname
      \renewenvironment{#1}%
        {\linenomath\csname gpold#1\endcsname}%
        {\csname gpoldend#1\endcsname\endlinenomath}}%
    \gpPatchForLineno{equation}\gpPatchForLineno{equation*}%
    \gpPatchForLineno{align}\gpPatchForLineno{align*}%
    \gpPatchForLineno{gather}\gpPatchForLineno{gather*}%
    \gpPatchForLineno{multline}\gpPatchForLineno{multline*}%
  }
\fi

\begin{document}

\maketitle
\etocdepthtag.toc{mtmain}

\begin{abstract}
Biologically plausible learning requires temporal credit assignment without
backpropagation through time (BPTT). Hamiltonian Echo Learning (HEL) 
achieves this by running a neural system twice: first, an \emph{inference} phase then an input-reversed \emph{echo} phase, and recovers exact BPTT gradients. We identify spatio-temporal sum-separability of the Hamiltonian as the structural condition making HEL's learning rule both spatially and
temporally local. 
We showed its efficiency in practice  by training end-to-end a Hopfield-inspired oscillatory RNN with dense, nonlinear recurrent connectivity in which HEL yields a contrastive Hebbian rule with constant memory.
This rule matches full BPTT and outperforms e-prop and truncated BPTT on time-series classification and regression. 
We then relax HEL's Hamiltonian-reversibility constraint which forces unbiological connectivity and activation patterns to derive \emph{Echo Learning} (EL). 
EL can be applied to arbitrary smooth dynamics and recovers exact gradients whenever the network satisfies two properties, \emph{reversibility} and \emph{self-adjointness}.
Both conditions can be enforced by a temporally local homeostatic loss, recovering near-BPTT gradient quality.
\end{abstract}

\section{Introduction}
\label{section:intro}

Learning from temporal sequences requires neural circuits to attribute credit to
synaptic contributions that may have occurred many timesteps in the past, this is the
\emph{temporal} credit assignment problem. In the brain, this must be solved
under the constraint of \emph{spatio-temporal locality}: each synapse can only use
information immediately available at its location at a given time, with limited global error
broadcast and no stored activation history. How biological circuits achieve
temporally precise, spatially local learning remains a central open question in
computational neuroscience.

Two algorithms compute the exact temporal gradient, both at prohibitive cost.
Backpropagation through time (BPTT~\citep{werbosBackpropagationTimeWhat1990})
replays the network backward through its stored activation trajectory at
$\mathcal{O}(TN)$ memory --- long taken to disqualify it as a candidate
biological learning rule. \emph{Real-time recurrent learning}
(RTRL~\citep{williamsLearningAlgorithmContinually1989}) avoids this by
computing the gradient online, but pays $\mathcal{O}(N^3)$ memory per
timestep, equally untenable in the brain. Biologically plausible
approximations of both have been proposed,
e-prop~\citep{bellecSolutionLearningDilemma2020} for RTRL,
GLE~\citep{ellenbergerBackpropagationSpaceTime2025} for BPTT, but each
relies on strong simplifying assumptions and cannot recover the correct loss gradient.

Hamiltonian Echo Learning (HEL) returns to the two-pass strategy of BPTT, but
runs both passes on the same neural substrate: an inference phase followed by
an input-reversed echo phase, with no stored trajectory and no separate backward
computational graph. Originally proposed as a learning rule for analog
hardware, HEL was introduced in two stages: Hamiltonian Echo
Backpropagation (HEB~\citep{lopez-pastorSelfLearningMachinesBased2023}) for
systems with static inputs and outputs, and Recurrent Hamiltonian Echo
Learning (RHEL~\citep{pourcelLearningLongRange2025}) for time-varying
input/output streams. Both HEB and RHEL exploits the time-reversal symmetry of
Hamiltonian dynamics to recover exact BPTT gradients
(Section~\ref{section:background}). HEL's central premise, however, is that
the network is a Hamiltonian, time-reversible dynamical system. Biological
circuits are not. The mismatch has two parts. 
\emph{First}, even within the Hamiltonian regime, HEL has so far been
applied only to diagonal recurrent blocks inside hybrid architectures~\citep{pourcelLearningLongRange2025}
(App.~\ref{app:prior_hel}), excluding the dense recurrent
connectivity ubiquitous in biological circuits.
\emph{Second}, biological
dynamics violate this structure outright: dissipation, asymmetric synaptic
weights, and standard activation functions all break Hamiltonian structure
and time-reversal symmetry, voiding HEL's exact-gradient guarantee.

\paragraph{Contributions.} 
This paper addresses both limitations in turn. First, we ask which Hamiltonian
architectures yield spatio-temporally local HEL learning rules. Second, we ask
whether exact gradient recovery requires Hamiltonian structure at all.

\begin{itemize}[leftmargin=*,topsep=2pt,itemsep=2pt]
    \item  We prove that a spatio-temporally sum-separable
    Hamiltonian implies spatio-temporally local HEL gradients
    (Theorem~\ref{thm:sum_sep}). We instantiate this result with a Hopfield-like
    oscillatory recurrent neural network (RNN), the first HEL-compatible architecture with dense
    off-diagonal recurrent connectivity, and derive a cumulative contrastive
    Hebbian learning rule that recovers exact BPTT gradients.

    \item We empirically demonstrated that this new architecture matches BPTT
    performance and outperforms its competitors (e-prop and truncated BPTT) on
    Heidelberg Digits and Copy-Paste task. Cosine-similarity analysis confirms
    that HEL computes the exact BPTT gradient direction throughout training but
    not e-prop and truncated BPTT.

    \item We extend HEL from Hamiltonian to arbitrary smooth dynamics
    $\dot{\state} = F(\state, \params, \inp)$, obtaining Echo Learning (EL). We prove
    that reversibility and self-adjointness of $F$ are necessary and sufficient for EL
    to recover exact gradients, and introduce a homeostatic loss that penalises
    violations of both conditions, enabling a network to self-organise into the
    exact-gradient regime without Hamiltonian constraints being imposed by architecture.

    \item We train a non-symmetric oscillatory RNN with EL and homeostasis on Heidelberg
    Digits across a range of structural asymmetries, demonstrating that homeostasis
    recovers near-BPTT gradient alignment and task accuracy at every tested deviation.
\end{itemize}
\section{Background}
\label{section:background}

This work builds upon HEL~\citep{pourcelLearningLongRange2025}, a learning
framework for Hamiltonian dynamical systems. HEL consists of a two-phase
protocol for computing the exact parameter gradients of the system. In this
section, we introduce HEL formally using abstract notations; instantiated for
Hamiltonian systems, this recovers the original HEL formulation; and
Section~\ref{section:model} reuses the same notations to extend HEL beyond the
Hamiltonian case.

\textbf{Inference phase.} We consider a continuous dynamical system parametrized
by $\params$ and receiving time-dependent external inputs $\inp \in
\mathbb{R}^d$. The state $\state \in \mathbb{R}^{n}$ evolves under the vector
field $F:\mathbb{R}^n \to \mathbb{R}^n$ such that:
\begin{equation}
\forall t \in [-T, 0], \quad
\dot{\state}(t) = F\left[\state(t), \params, \inp(t)\right],
\label{eq:general_dynamics}
\end{equation}

\textbf{Training objective.} The training objective is to minimize a loss
accumulated over the inference trajectory:
\begin{equation}
    \Loss = \int_{-T}^{0} \loss\left[\state(t), t\right] \, dt.
    \label{eq:loss}
\end{equation}

\textbf{Echo phase.} For training, HEL leverages a second forward run, the
\emph{echo phase}. This phase directly mirrors the inference phase: under
reversibility conditions (see below) the unperturbed system revisits (in reverse
order) the same states. The echo state $\state^e \in \mathbb{R}^n$ is
initialized from the $\invol$-flipped terminal state of the inference phase,
where $\invol$ is an involution ($\invol^2 = \mathbf{I}$). It then evolves under
the same vector field $F$ as the inference phase, but with both the input $\inp(-t)$ and the target entering $\loss[\cdot,-t]$ presented
in reverse temporal order. An additional perturbation of amplitude $\nudging \in
\mathbb{R}$ injects the loss gradient into the dynamics via an invertible
reading matrix $\readmat$:
\begin{equation}
\forall t \in [0, T], \quad \dot{\state}^e(t, \nudging)
    = F\!\left[\state^e(t, \nudging),\,\params,\,\inp(-t)\right]
    + \nudging\,\readmat^{-1}\!\grad{\state^e}\loss\!\left[\state^e(t, \nudging), -t\right],
    \quad \state^e(0, \nudging) = \invol\,\state(0),
\label{eq:echo_general}
\end{equation}
where superscript $e$ denotes echo-phase quantities.
We call the echo at zero nudging, $\state^e(t,0)$, the \emph{free echo}.

\textbf{Conditions for HEL.} For HEL theoretical guarantees (Theorem~3.1
in~\citep{pourcelLearningLongRange2025}) to hold, two conditions are
necessary:

\emph{(i) Hamiltonian structure.} $F$ derives from a scalar Hamiltonian function
$\Ham:\mathbb{R}^{2n} \to \mathbb{R}$, so that the state $\state \in
\mathbb{R}^{2n}$ evolves under Hamilton's equation, $\dot{\state} =
\symp\,\grad{\state}\Ham\left[\state, \params, \inp\right]$, i.e., $F =
\symp\,\grad{\state}\Ham$, where $\symp := \begin{bsmallmatrix} 0 & \mathbf{I}
\\ -\mathbf{I} & 0 \end{bsmallmatrix}$ is the symplectic matrix.

\emph{(ii) $\invol$-reversible Hamiltonian.} $\Ham$ is invariant under the
involution $\invol$, $\Ham(\invol\state)=\Ham(\state)$. 

Condition (ii) generalizes the reversibility condition in \citet{pourcelLearningLongRange2025} to arbitrary $\invol$.
The original formulation uses $\invol=\begin{bsmallmatrix} \mathbf{I} & 0 \\ 0 & -\mathbf{I} \end{bsmallmatrix}$, which leaves position-like coordinates unchanged while flipping momentum-like coordinates.
Conditions (i) and (ii) together ensure the reversibility of the dynamics: the free echo exactly retraces the inference trajectory, $\forall t \in [0, T]$, $\state^e(t, 0) = \invol\,\state(-t)$.

\textbf{HEL gradient estimator.} Under conditions~(i) and~(ii), training starts
with an inference phase governed by Eq.~\eqref{eq:general_dynamics}, followed by
a single echo phase governed by Eq.~\eqref{eq:echo_general} that nudges the
dynamics with the error signal. During each phase, $\grad{\params}\Ham$ is
accumulated along the trajectory and the difference between the two accumulators
yields the parameter update. Throughout this paper, we use the following
two-phase rewriting of the original HEL estimator (derived
from~\citep{pourcelLearningLongRange2025} in
Appendix~\ref{sec:appendix_hel_two_run}):
\begin{equation}
    \grad{\params} \Loss = \int_0^T \lim_{\nudging \to 0} \hel_{\params}(t,\nudging)\,dt,
    \label{theorem:hel}
\end{equation}
where:
\begin{equation}
    \hel_{\params} (t, \nudging) :=
    - \frac{1}{\nudging} \left[
    \grad{\params} \Ham\left[ \state^e(t,\nudging), \params, \inp(-t)\right]
    - \grad{\params} \Ham\left[ \state(-t), \params, \inp(-t) \right]
    \right],
    \label{eq:delta_hel}
\end{equation}
While this estimator is exact in theory, its practical and biological
applicability rests on several non-trivial requirements.

\textbf{Problem Statement.} This paper addresses three open questions that
determine whether echo learning is a viable theory of temporal credit assignment
in biological neural networks:
\begin{enumerate}
    \item Under which conditions is the HEL learning rule Eq.~\eqref{eq:delta_hel} local
    in space and time?
    \item Can these conditions be met while retaining empirical performance?
    \item Can HEL be extended beyond the idealized setting of Hamiltonian
    reversible systems to arbitrary neural dynamics? 
\end{enumerate}
\section{Methods}
\label{section:model}

\subsection{A dense Hopfield-Hamiltonian oscillatory network}
\label{subsec:hopfield_hamiltonian}

Recurrent connectivity in the brain is dense: every cortical neuron receives
input from thousands of others. 
Yet HEL has so far been applied only to diagonal recurrent blocks, combined with feedforward blocks trained by backpropagation~\citep{pourcelLearningLongRange2025} (see App.~\ref{app:prior_hel} for a detailed comparison). Below we introduce and trained end-to-end a model that satisfies HEL conditions while remaining dense and nonlinear.

\textbf{Hamiltonian function.} We instantiate the HEL framework with a dense,
Hopfield-inspired oscillatory neural network that extends the architecture
of~\citep{scellierEquilibriumPropagationBridging2017,scellierDeepLearningTheory2021}
from equilibrium to oscillatory dynamics. The network is described by the
Hamiltonian function:
\begin{equation}
    \Ham \left[\state, \params, \inp\right] := \frac{1}{2}\sum_i \momcomp_i^2
    + \frac{1}{2}\sum_{i,j} \Wrec_{ij}\,\act(\statecomp_i)\act(\statecomp_j)
    + \sum_i b_i\,\act(\statecomp_i)
    + \sum_{i, k} \Binp_{ik}\, \act(\statecomp_i) \inpcomp_k,
\label{eq:hopfield_like_hamiltonian}
\end{equation}
where $\inpcomp_k$ is the input at channel $k$, $\statecomp_i$ the activity of
neuron $i$, $\momcomp_i$ its conjugate momentum, $\Binp_{ik}$ the input weight from
channel $k$ to neuron $i$, $\act=\tanh$ a saturating nonlinearity, and
$\params=\{\Wrec,\bias\}$ the trainable parameters with symmetric recurrent connectivity
$(\Wrec=\Wrec^\top)$. Following the Hamiltonian
brain hypothesis~\citep{aitchisonHamiltonianBrainEfficient2016}, each pair
$(\statecomp_i,\momcomp_i)$ constitutes a 2D oscillatory unit.

\textbf{Neural dynamics.} Hamilton's equations applied to Eq.~\eqref{eq:hopfield_like_hamiltonian} give:
\begin{equation}
\dot{\statecomp}_i = \momcomp_i, \qquad
\dot{\momcomp}_i = - \act'(\statecomp_i)\,
\left[
\sum_j \Wrec_{ij}\, \act(\statecomp_j)
+ \biascomp_i
+ \sum_k \Binp_{ik}\, \inpcomp_k
\right]
\label{eq:neuron_wise_hopfield_like_dynamics}
\end{equation}
The factor $\act'(\statecomp_i)$ modulates neuronal sensitivity, causing neurons
that saturate at extreme activations to become less responsive to inputs.

\textbf{Learning rule.} Applying Eq.\eqref{eq:delta_hel} to the Hamiltonian in
Eq.\eqref{eq:hopfield_like_hamiltonian} with a squared-error loss $\loss :=
\frac{1}{2}|\state(t)-\tgt(t)|^2$ yields a contrastive Hebbian update
rule:
\begin{equation}
    \Delta \Wrec_{ij} \propto \int_0^{T}
    \left[
    \act(\statecomp_i^e(t, \nudging))\act(\statecomp_j^e(t, \nudging))
     - \act(\statecomp_i(-t))\act(\statecomp_j(-t))
    \right]\, dt.
\label{eq:hopfield_learning_rule}
\end{equation}
Crucially, the update for synapse $(i,j)$ depends only on the activities of
neurons $i$ and $j$ during both phases ($\statecomp_i, \statecomp_j$ and
$\statecomp_i^e, \statecomp_j^e$). 

\textbf{Single-accumulator implementation.} Each synapse $(i,j)$
maintains a scalar eligibility trace:
\begin{equation}
    \dot a_{ij}(t) = s(t)\,\act(\statecomp_i(t))\,\act(\statecomp_j(t)),
    \quad a_{ij}(-T)=0,
    \quad s(t) =
    \begin{cases}
        -1, & t\in[-T,0] \ \text{(inference)},\\
        +1, & t\in[0,T] \ \text{(echo)},
    \end{cases}
    \label{eq:single_accumulator}
\end{equation}
where $\statecomp_i(t)$ denotes the activity physically present at neuron $i$
at time $t$: the inference state for $t<0$, the echo state
$\statecomp^e_i(t,\nudging)$ for $t>0$. The weight is then updated once at
$T$, $\Delta\Wrec_{ij}\propto a_{ij}(T)$, and $a_{ij}(T)$ equals
the integral of Eq.~\eqref{eq:hopfield_learning_rule}. The integrand is
instantaneous in time and no cross-time pairing of quantities ever occurs.
The signal $s(t)$ is the only non-local quantity. It is a single global scalar
shared by all synapses, it carries no task, error, or target information, and
it is the same phase variable that any contrastive learning algorithm requires.
This locality in space and time is not incidental: it follows
directly from the spatio-temporal sum-separable structure of $\Ham$ in
Eq.~\eqref{eq:hopfield_like_hamiltonian}, which we now formalize.

\subsection{Extending sum-separability to the spatio-temporal domain}
\label{subsec:sum_sep}

In energy-based models sum-separability is a statement about spatial locality:
the global energy decomposes as $E = \sum_k E_k$, where each $E_k$ depends only
on $\param_k$ and its adjacent state variables, so $\partial E/\partial
\param_k$ is purely local~\cite[Eq. 2.5]{scellierDeepLearningTheory2021}. For
learning rules derived along a trajectory, we extend sum-separability to
the temporal domain.

\begin{definition}[Spatio-temporal sum-separability]
\label{def:spatiotemporal_sum_sep}
Let $\mathcal{I}_k(t)$ denote the state and input variables available
at the site of parameter $\param_k$ at time $t$. A Hamiltonian function $\Ham$
is \emph{spatio-temporally sum-separable} if it is instantaneous in time,
$\Ham=\Ham[\state(t),\params,\inp(t)]$, and admits a decomposition of the form:
\begin{equation}
    \Ham[\state(t), \params, \inp(t)]
    =
    \Ham_0[\state(t), \inp(t)]
    +
    \sum_k \Ham_k[\mathcal{I}_k(t), \param_k],
    \label{eq:spatiotemporal_sum_sep}
\end{equation}
where $\Ham_0$ is independent of the trainable parameters.
\end{definition}

Unlike spatial sum-separability, which does not constrain cross-time dependence,
spatio-temporal sum-separability additionally requires the Hamiltonian to be
instantaneous (depending only on $\state(t)$, not the full trajectory), so that
the only remaining cross-time coupling for computing HEL gradients is additive
accumulation in the trace.

\textbf{Local variable: an example.} In Definition~\ref{def:spatiotemporal_sum_sep},
$\mathcal{I}_k(t)$ is the set of the variables physically co-located with the
parameter~$\param_k$, i.e.\ those a neuron or synapse can read at its own endpoints
without any additional communication channel (no transposed weights, no global
broadcast, no access to third-party neurons).
In a point-neuron model, parameters are of two types.
\emph{(1) Neuron-local parameters, $k=i$} (e.g.\ a bias):
$\mathcal{I}_i(t)$ is the state of neuron $i$ alone ($(\statecomp_i,\momcomp_i)$ in the network of \S\ref{subsec:hopfield_hamiltonian}).
\emph{(2) Synaptic parameters, $k=(i,j)$.} For a recurrent synapse
between neurons $i$ and $j$, $\mathcal{I}_{ij}(t)$ consists of the states
of neurons $i$ and $j$, i.e.\ the states at the synapse's two endpoints ($(\statecomp_i,\momcomp_i,\statecomp_j,\momcomp_j)$ in the network of \S\ref{subsec:hopfield_hamiltonian}).
The learning rule of Eq.~\eqref{eq:hopfield_learning_rule} is an instance
of case~(2): the update of $\Wrec_{ij}$ reads only the states of neurons $i$
and $j$. We write $\mathcal{I}_k^e(t,\nudging)$ for the same variables along
the nudged echo.

\begin{theorem}[Spatio-temporal locality of HEL]
\label{thm:sum_sep}
If $\Ham$ is spatio-temporally sum-separable, then
\begin{equation}
    \frac{\mathrm{d}\Loss}{\mathrm{d}\param_k}
    \;=\;
    \lim_{\nudging\to0}\frac{1}{\nudging}
    \!\left[
    \int_{-T}^{0}\!\!
    \frac{\partial \Ham_k}{\partial \param_k}
    \!\left[\mathcal{I}_k(t), \param_k\right]\,\mathrm{d}t
    \;-\;
    \int_{0}^{T}\!\!
    \frac{\partial \Ham_k}{\partial \param_k}
    \!\left[\mathcal{I}_k^e(t,\nudging), \param_k\right]\,\mathrm{d}t
    \right].
    \label{eq:hel_unified}
\end{equation}
\end{theorem}

The two integrals run over the inference and echo phases in physical
wall-clock time. Each integrand depends only on variables at site $k$
(spatial locality) and on the trajectory at a single instant (temporal
locality), so each synapse maintains a single scalar accumulator that
integrates the local integrand in real time across both phases — with one
sign during inference and the opposite sign during the echo. This recovers
the contrastive Hebbian two-phase structure of HEL without ever requiring
simultaneous access to inference and echo variables. Proof in
Appendix~\ref{app:sum_sep_proof}.

\subsection{Echo Learning}
\label{subsec:echo_learning}

In this section, we introduce the Echo Learning (EL) framework that
extends the HEL learning protocol to non-Hamiltonian systems for which
Eq.~\eqref{eq:delta_hel} cannot be specified. We first introduce EL as a heuristic applicable to any dynamics $F$ (\S\ref{subsubsec:el_heuristic}) and then identify two conditions on the involution $\invol$ and reading matrix $\readmat$ under which our gradient estimator is exact (\S\ref{subsubsec:el_exactness}).

\subsubsection{Echo Learning heuristic for arbitrary dynamics}
\label{subsubsec:el_heuristic}

\textbf{Contrastive displacement.}
The nudged echo phase produces a displacement relative to the free echo:
\begin{equation}
    \contrdispl(t, \nudging) :=
    \frac{\state^e(t, \nudging) - \state^e(t, 0)}{\nudging}
    \label{eq:contrastive_displacement}
\end{equation}
The EL gradient estimator introduced below is exact when the read displacement
$\readmat\,\contrdispl$ acts as a faithful proxy for the adjoint state
$\adj$, which we now introduce.

\textbf{Adjoint-state method.} 
Computing $\grad{\params}\Loss$ via the adjoint-state method relies on
the \emph{adjoint state} $\adj\in\mathbb{R}^{n}$, which satisfies the backward ODE:
\begin{equation}
    \forall t \in [0, T], \quad
    \dot{\adj}(t) = \bigl(\JacF[\state(-t), \params, \inp(-t)]\bigr)^{\!\top}\adj(t)
    + \grad{\state}\loss[\state(-t), -t],
    \qquad \adj(0) = 0,
    \label{eq:adjoint}
\end{equation}
with $\adj(t) = \grad{\state(-t)}\Loss$ along the trajectory. The parameter
gradient is then:
\begin{equation}
    \grad{\params}\Loss = \int_{0}^T \bigl(\partial_{\params}
    F[\state(-t),\params,\inp(-t)]\bigr)^{\!\top}\!\adj(t)\,\mathrm{d}t.
    \label{eq:adjoint_param_grad}
\end{equation}
The adjoint-state method is the continuous-time form of backpropagation through
time: discretizing Eqs.~\eqref{eq:adjoint}--\eqref{eq:adjoint_param_grad} with
the same scheme used to integrate the forward dynamics recovers the BPTT
update we report as the empirical reference in \S\ref{section:results}. We use
``adjoint'' when working with the continuous-time formulation below, and
``BPTT'' when comparing against the autograd baseline in figures and tables.

\textbf{EL heuristic update.} EL replaces the adjoint state $\adj(t)$ in
Eq.~\eqref{eq:adjoint_param_grad} by the read displacement
$\readmat\,\contrdispl(t,\nudging)$, which gives the EL update:
\begin{equation}
    \el_{\params} (t, \nudging) := \Bigl(\partial_{\params} F\bigl[\state(-t), \params,
    \inp(-t)\bigr]\Bigr)^{\!\top} \readmat\,\contrdispl(t, \nudging).
    \label{eq:delta_el}
\end{equation}
Integrated over the echo phase, it gives the EL
gradient estimate:
\begin{equation}
    \int_0^T \lim_{\nudging \to 0} \el_{\params}(t,\nudging)\,\mathrm{d}t.
    \label{eq:el_estimate}
\end{equation}

Computing $\el_{\params}$ only requires the vector field $F$, the pair
$(\invol,\readmat)$, the inference trajectory, and the nudged and free echoes of
Eq.~\eqref{eq:contrastive_displacement}, so the EL update can be applied to any
dynamics $F$.

\subsubsection{When does EL recover the true gradient?}
\label{subsubsec:el_exactness}

\textbf{Conditions for EL.} EL recovers the
true gradient as $\nudging \to 0$,
\begin{equation}
    \grad{\params} \Loss = \int_0^T \lim_{\nudging \to 0} \el_{\params}(t,\nudging)\,\mathrm{d}t,
    \label{eq:el}
\end{equation}
if the following two conditions hold along the
inference trajectory (Theorem~\ref{thm:gel_exactness}):

\emph{(i) $\readmat$-self-adjointness.} The linearized transport at the
involuted state, after reading by $\readmat$, matches the adjoint transport:
\begin{equation}
    \forall t \in [-T, 0], \quad
    \readmat\,\JacF[\invol\,\state(t),\, \params,\, \inp(t)]
    \;=\;
    \JacF[\state(t),\, \params,\, \inp(t)]^{\!\top}\readmat.
    \label{eq:self_adjoint}
\end{equation}

\emph{(ii) $\invol$-reversibility.} $F$ is reversible with respect to the involution $\invol$:
\begin{equation}
    \forall t \in [-T, 0], \quad
    F[\invol\,\state(t),\, \params,\, \inp(t)]
    = -\invol\, F[\state(t),\, \params,\, \inp(t)].
    \label{eq:reversibility}
\end{equation}

\begin{theorem}[Exactness of EL gradient estimator]
\label{thm:gel_exactness}
Consider the inference dynamics in Eq.~\eqref{eq:general_dynamics} and the echo
phase in Eq.~\eqref{eq:echo_general} for a smooth vector field $F$, an
involution $\invol^2=\mathbf{I}$, an invertible reading matrix $\readmat$,
and a loss compatible with $\invol$, i.e.\
$\grad{\state}\loss[\invol\,\state(t),t]=\grad{\state}\loss[\state(t),t]$
(Eq.~\eqref{eq:loss_involution_compat})\footnote{With
$\invol=\mathrm{diag}(\mathbf I,-\mathbf I)$, this holds for any loss that reads
out the positions only, as in all our EL experiments
(Appendix~\ref{sec:appendix_experiments}).}. If conditions~(i) and~(ii) hold along
the inference trajectory, then
(a)~$\state^e(t,0)=\invol\,\state(-t)$,
(b)~$\readmat\,\contrdispl(t,\nudging)\to\adj(t)$ as $\nudging\to0$, and
(c)~Eq.~\eqref{eq:el} holds. 
Conversely, if Eq.~\eqref{eq:el} is exact
for every admissible loss, i.e. every loss compatible with $\invol$, and every smooth, possibly time-dependent, parameterization of $F$,
conditions~(i) and~(ii) must hold along the inference trajectory.
\end{theorem}

Intuitively, condition~(i) makes the read echo displacement
$\readmat\contrdispl$ evolve like the adjoint. Condition~(ii) makes the free echo retrace the inference trajectory, $\state^e(t,0)=\invol\,\state(-t)$, so
this adjoint-like signal is evaluated at the same states as BPTT\@. The converse
states that these two geometric requirements are also necessary: any exact
echo-based estimator must produce a displacement that tracks the adjoint and
must retrace the inference states. The full proof is given in
Appendix~\ref{app:gel_exactness_proof}.

\textbf{Relation to HEL.} Conditions~(i)--(ii) generalize the HEL conditions of Section~\ref{section:background}. With the
HEL pair $(\invol,\readmat)$ of Section~\ref{section:background}, a Hamiltonian
field $F=\symp\grad{\state}\Ham$ with $\invol$-invariant $\Ham$ satisfies both:
its Jacobian $\JacF=\symp\Hess_{\state}\Ham$ satisfies
Eq.~\eqref{eq:self_adjoint}, and $\invol\symp\invol=-\symp$ makes it $\invol$-reversible. Empirically, the conditions only need to hold approximately to recover BPTT performance
(\S\ref{subsec:homeostasis}, Fig.~\ref{fig:el_training}, bottom row).

\textbf{Choice of $(\invol,\readmat)$.} The pair $(\invol,\readmat)$ cannot be set freely: it must satisfy
conditions~(i)--(ii) for the system at hand (Appendix~\ref{app:K_Lambda} discusses how this setting is made and additionally applies it to another model motivated by neuroscience, the Dale-constrained E/I network).

\textbf{Locality of EL.}
EL inherits the locality advantages of HEL. It is always local in time: in the infinitesimal echo limit, Eq.~\eqref{eq:delta_el} decomposes into two phase-wise integrals matching Eq.~\eqref{eq:hel_unified}, with one sign during inference and the opposite sign during the echo. 
Its spatial locality follows from a vector-field analogue of spatial sum-separability: when each parameter enters only local
components of $F$, the EL estimator decomposes into synapse-local factors.
Appendix~\ref{app:el_locality} gives the general decomposition, and
Appendix~\ref{app:el_cornn_locality} verifies the spatial condition for the
model used in our experiments.

\subsection{Homeostatic plasticity enforces the EL correctness conditions}
\label{subsec:homeostasis}

In a biological network, neither reversibility nor self-adjointness can be
guaranteed a priori. Rather than enforcing them by construction, we add a
learning objective that penalises their violation, driving the network to
self-organise into a regime where EL is exact.

We quantify the violation of each condition by a matrix residual. Reordering
terms in Eq.~\eqref{eq:reversibility} and Eq.~\eqref{eq:self_adjoint} gives the
reversibility and self-adjoint residuals, defined pointwise along the trajectory:
\begin{align}
    R[\state(t), \params] &:= F[\invol\,\state(t),\, \params,\, \inp(t)]
    + \invol\, F[\state(t),\, \params,\, \inp(t)],
    \label{eq:residual_R}\\
    E[\state(t), \params] &:= \readmat\,\JacF[\invol\,\state(t),\, \params,\, \inp(t)]
    - \JacF[\state(t),\, \params,\, \inp(t)]^{\!\top}\readmat,
    \label{eq:residual_E}
\end{align}
for $t \in [-T, 0]$.
Both residuals vanish exactly when their respective conditions hold.

Inspired by Jacobian homeostasis for Equilibrium
Propagation~\citep{laborieuxImprovingEquilibriumPropagation2024}, we enforce
the correctness conditions by adding a homeostatic loss that penalises the
Frobenius norms of $R$ and $E$ along the full inference trajectory:
\begin{equation}
    \Loss_{\mathrm{homeo}}(\params)
    \;=\; \int_{-T}^{0}
    \Bigl(\|R[\state(t), \params]\|_F^2 + \|E[\state(t), \params]\|_F^2\Bigr)\,\mathrm{d}t,
    \qquad
    \Loss_{\mathrm{total}} = \Loss_{\mathrm{task}} + \homeocoef\,\Loss_{\mathrm{homeo}}.
    \label{eq:homeo_loss}
\end{equation}

Using the locality criterion above, the exact homeostatic objective is local in
time. Treating the trajectory samples $\{\state(t)\}_t$ as fixed with respect to
$\params$, its partial derivative decomposes into instantaneous contributions:
\begin{equation}
    \grad{\params}\Loss_{\mathrm{homeo}}
    =\int_{-T}^{0}\homeo_{\params}(t)\,\mathrm{d}t,
    \quad
    \homeo_{\params}(t):=\grad{\params}
    \bigl(\|R[\state(t),\params]\|_F^2+\|E[\state(t),\params]\|_F^2\bigr).
    \label{eq:homeo_grad}
\end{equation}

Each term differentiates only $F_{\params}$ and its Jacobian at the current
operating point, without backpropagating through the trajectory. This exact
homeostatic update is therefore temporally local, but generally not spatially
local: updating synapse $(k,l)$ requires transposed Jacobian information such as
$[\JacF]_{lk}$, which is not necessarily available at that synapse
(Appendix~\ref{app:homeo_nonlocal} illustrates this in the linear case).
Its time and memory cost, with and without a closed form, is derived and
compared with BPTT and RTRL in Appendix~\ref{app:complexity}
(Table~\ref{tab:complexity}).

\textbf{Application: coRNN--Hopfield network.}
Building on the biologically-motivated oscillatory model
\emph{coRNN}~\citep{ruschCoRNN2021}, we extend the Hopfield-style Hamiltonian
model of \S\ref{subsec:hopfield_hamiltonian} as follows:
\begin{equation}
    \dot{\statecomp}_i = \momcomp_i, \quad
    \dot{\momcomp}_i =
      \sum_j \Wrec_{ij}\,\act(\statecomp_j)
      + \sum_j \Vvel_{ij}\,\act(\momcomp_j)
      + \sum_k \Binp_{ik}\,\inpcomp_k
      + \biascomp_i
      - \posdecaycomp_i\,\statecomp_i
      - \dampveccomp_i\,\momcomp_i,
    \label{eq:cornn_hopfield_dynamics}
\end{equation}
with trainable parameters $\params = (\Wrec, \Vvel, \Binp, \bias, \posdecay, \dampvec)$.
Relative to Eq.~\eqref{eq:neuron_wise_hopfield_like_dynamics}, this architecture
deliberately relaxes three structural assumptions of HEL\@:
(i)~$\Wrec$ is asymmetric;
(ii)~explicit damping in the terms $\dampveccomp_i\,\statecomp_i$ and $\sum_j \Vvel_{ij}\,\act(\momcomp_j)$ introduces dissipation;
(iii)~the force uses $\Wrec\act(\state)$ directly rather than the
$\act'(\bm\state)\odot\Wrec\act(\bm\state)$ form required for a Hamiltonian potential.
This makes the coRNN--Hopfield network a stress test for EL outside
the Hamiltonian regime, where the homeostatic loss must enforce
conditions~(i)--(ii) during training rather than by architectural design.
In all reported experiments, both $\invol$ and $\readmat$ are fixed by hand to the HEL pair of Section~\ref{section:background},
$\invol=\bigl(\begin{smallmatrix}\mathbf I&0\\ 0&-\mathbf I\end{smallmatrix}\bigr)$ and
$\readmat=\bigl(\begin{smallmatrix}0&\mathbf I\\ \mathbf I&0\end{smallmatrix}\bigr)$, only $F_{\params}$ is trained.

The Frobenius norms of the R and E residuals for this network admit closed forms (Appendix~\ref{app:cornn_residuals}) showing that homeostasis acts only on $(\Wrec,\Vvel,\dampvec)$ and that penalising $\|E\|_F^2$ alone enforces both conditions, whereas penalising $\|R\|_F^2$ alone leaves the asymmetry of $\Wrec$ unconstrained; \S\ref{subsec:results_homeostasis} tests this prediction.
\section{Results}
\label{section:results}

\subsection{Dense Hamiltonian RNN matches BPTT via contrastive Hebbian learning}
\label{subsec:results_hel_dense}

\begin{wraptable}[13]{r}{0.52\linewidth}
\centering
\vspace*{-11pt} 
\caption{\textbf{Performance on temporal benchmarks.}
Accuracy on the Heidelberg Digits and Copy--Paste tasks (5 seeds, mean $\pm$
s.e.m.). HEL matches the performance of backpropagation through time (BPTT) and
outperforms other biologically plausible learning rules.}
\label{tab:results_hopfield_like_HD_Copy}
\begin{tabular}{@{}lcc@{}}
\toprule
Method & Heidelberg-Digits & Copy-Paste \\
\midrule
\textsc{Truncated} & 79.19 $\pm$ 2.01  & 71.49 $\pm$ 1.58 \\
\textsc{Eprop}     & 70.51 $\pm$ 1.13  & 77.23 $\pm$ 0.50 \\
\textsc{Hel}       & \textbf{95.61 $\pm$ 0.34}  & \textbf{94.87 $\pm$ 0.27} \\
\midrule
\textsc{Bptt}      & 95.41 $\pm$ 0.33  & 95.37 $\pm$ 0.21 \\
\bottomrule
\end{tabular}
\end{wraptable}

\begin{figure}
    \vspace{-25pt}
    \centering
\includegraphics[width=0.8\linewidth]{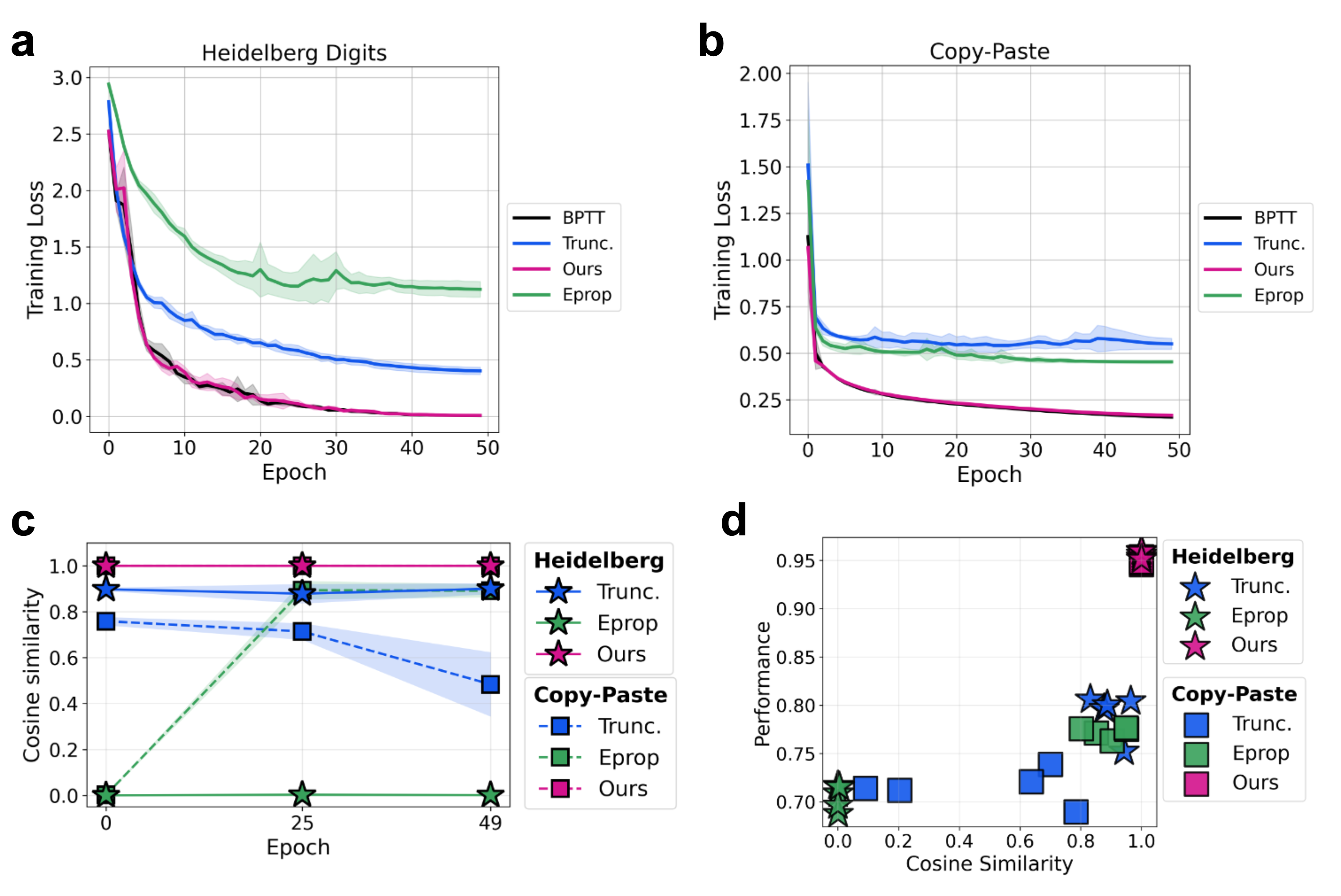}
    \caption{\textbf{HEL closely matches backpropagation through time on temporal benchmarks.}
    (a,b) Training loss over time on the Heidelberg Digits and Copy--Paste tasks.
    (c) Cosine similarity between gradients computed by different methods and BPTT.
    (d) Task performance as a function of gradient similarity, showing a strong correlation between accurate temporal gradients and learning performance.
    All panels show $n=5$ seeds; shaded areas indicate standard deviation in (a,b) and s.e.m. in (c).}
\label{fig:bioplausible_training_methods}
    \vspace{-10pt}
\end{figure}

We evaluate the single-layer Hamiltonian oscillatory RNN of
\S\ref{subsec:hopfield_hamiltonian}, the first HEL-compatible architecture with dense
off-diagonal recurrent connectivity, on two temporal benchmarks. The first
benchmark, Heidelberg Digits (HD)~\citep{cramerHeidelbergSpikingData2022}, is a
10-class spoken-digit classification task using mel-spectrogram inputs recorded
in German and English. The second, Copy-Paste (Copy)~\citep{hochreiterLongShortTermMemory1997}, requires recalling 400-step sequences of 3-bit patterns after a variable delay, directly probing long-range
temporal credit assignment: solving it forces the network to tune its recurrent
dynamics to bridge extended temporal gaps.

The poor performance of truncated BPTT (1 step) on both benchmarks confirms
that they demand accurate long-range gradient propagation
(Table~\ref{tab:results_hopfield_like_HD_Copy}): cutting gradient flow in time prevents the network from learning the dependencies each task requires. All methods were trained for 50 epochs from identical initializations, with only
learning rates (and, for HEL, the nudging scale $\nudging$) tuned via grid search. Under these controlled conditions, HEL overcomes the limitations of truncated BPTT and e-prop \citep{bellecSolutionLearningDilemma2020}, matching full BPTT accuracy while outperforming both biologically plausible baselines on compact architectures (64--128 units; $<$20K parameters, Table~\ref{tab:results_hopfield_like_HD_Copy}).

To verify empirically the theoretical guarantee established in
\S\ref{subsec:hopfield_hamiltonian} (that HEL recovers exact BPTT gradients) we
measure the cosine similarity between the weight updates produced by each method
and those of full BPTT throughout training. HEL maintains near-perfect
alignment with BPTT, while e-prop and truncated BPTT show only partial overlap
(Fig.~\ref{fig:bioplausible_training_methods}), confirming that they approximate
the true gradient only coarsely. This gradient-level correspondence directly
explains the performance gap in Table~\ref{tab:results_hopfield_like_HD_Copy}
and provides empirical support for the core theoretical result of
\S\ref{subsec:hopfield_hamiltonian}: reversible dynamics combined with HEL reproduce exact
BPTT gradients within a biologically plausible learning framework.

\subsection{Homeostatic plasticity restores gradient correctness beyond the Hamiltonian regime}
\label{subsec:results_homeostasis}

\begin{wrapfigure}[19]{r}{0.5\linewidth}
  \centering
  \vspace*{-10pt}
  \includegraphics[width=\linewidth]{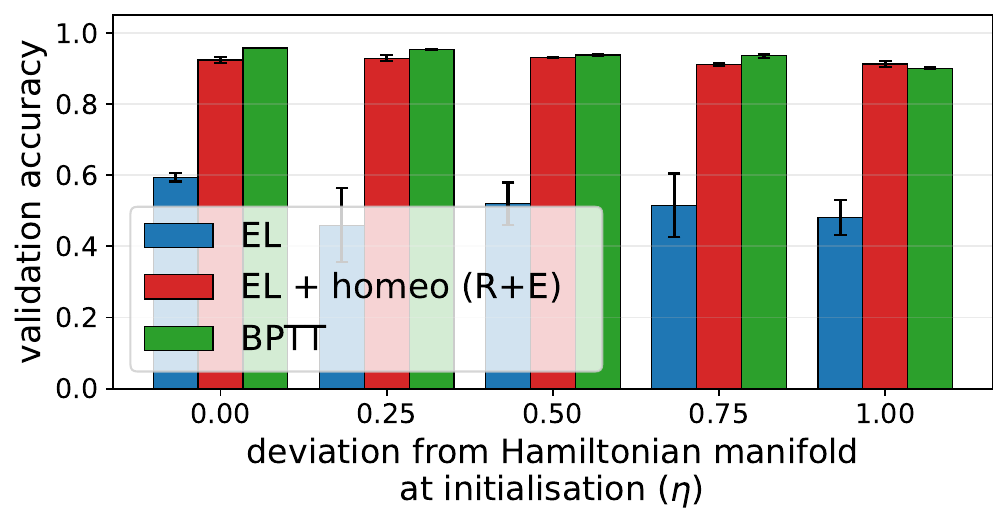}
  \caption{\textbf{EL + homeostatic loss recovers BPTT-level accuracy across all deviations.}
    Validation accuracy on Heidelberg Digits across five initial deviations from
    the EL-exact manifold of the coRNN--Hopfield network (3 seeds, mean $\pm$ SEM,
    averaged over the last 3 epochs). 
    Bare EL (blue) remains far below BPTT at every deviation; adding the exact homeostatic loss with constant
    $\homeocoef=30$ (red) brings accuracy to within the standard error of full
    BPTT (green).}
  \label{fig:el_alignment}
\end{wrapfigure}

We apply EL with homeostatic training to the coRNN--Hopfield network
(Eq.~\eqref{eq:cornn_hopfield_dynamics}, \S\ref{subsec:homeostasis}), which
deliberately breaks three structural assumptions that make HEL exact in the Hopfield-inspired model.
The initial deviation $\dev\in[0,1]$ controls how far the randomly-drawn
$\params_0$ sits from the EL-exact manifold where $\Loss_{\rm homeo}$ vanishes.
We draw random $\Wrec_{\rm rand}, \Vvel_{\rm rand}, \dampvec_{\rm rand}$ and
form the on-manifold proxy $\Wrec_{\rm proj} = (\Wrec_{\rm rand} + \Wrec_{\rm
rand}^{\!\top})/2$, $\Vvel_{\rm proj} = 0$, $\dampvec_{\rm proj} = 0$, then
initialize as $\params_0 = (1-\dev)\,\params_{\rm proj} +
\dev\,\params_{\rm rand}$.

Fig.~\ref{fig:el_alignment} quantifies this on Heidelberg Digits.
Even at $\dev=0$, bare EL performs poorly: task gradients push weights off
the manifold during training, and homeostatic pressure is necessary to bring
them back.
Homeostatic training recovers BPTT-level accuracy across all deviations
(${\sim}0.92$--$0.94$ vs.\ ${\sim}0.92$--$0.96$ for BPTT), whereas bare EL
stalls well below BPTT accuracy regardless of initialization. Together, these results
show that the structural correctness conditions for EL can be
\emph{learned} and need not be built into the architecture by design.

\begin{figure}
  \centering
  \vspace{-25pt}
  \includegraphics[width=\linewidth]{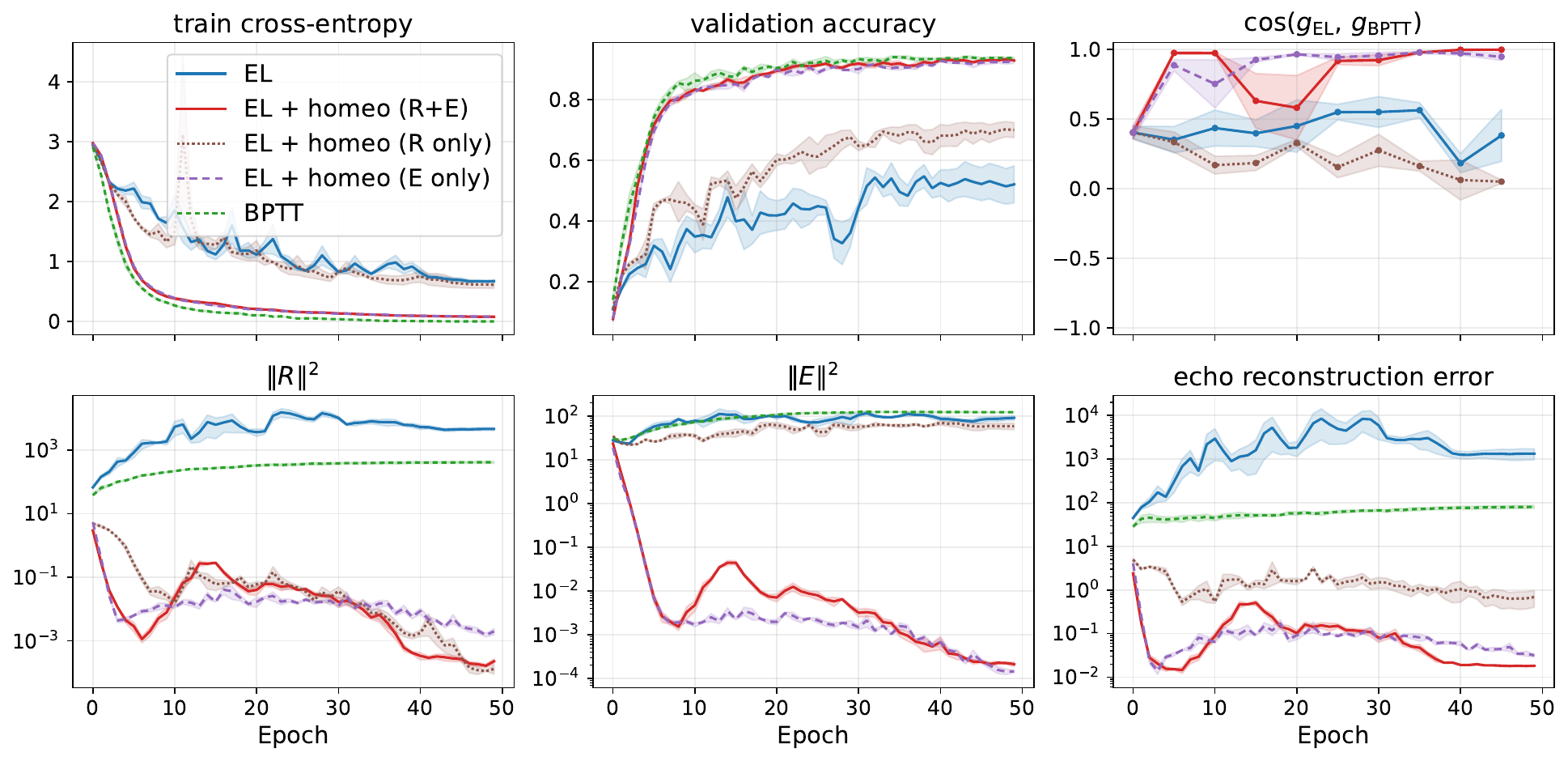}
  \caption{\textbf{The $\|E\|^2$ residual alone drives homeostasis; $\|R\|^2$ vanishes implicitly.}
    Training trajectories and per-residual ablation at deviation $0.50$ (3 seeds, mean $\pm$ SEM bands).
    \emph{Top:} training cross-entropy, validation accuracy, and
    $\cos(g_{\rm EL},g_{\rm BPTT})$ on $\Wrec$ (fixed mini-batch, logged
    every five epochs). \emph{Bottom:} the two structural residuals
    $\|R\|^2$, $\|E\|^2$, and the reconstruction error of the free echo,
    $\|\state^e(t,0)-\invol\,\state(-t)\|^2$, the squared deviation of
    the free echo from the involuted inference trajectory, averaged
    over time and data-samples (all log scale).
    Five conditions: bare EL (blue), EL + homeo with both residuals
    on (red), R-ablated (loss = $\|E\|^2$ only; purple dashed),
    E-ablated (loss = $\|R\|^2$ only; brown dotted), and BPTT
    (green dashed; reference).}
    \vspace{-10pt}
  \label{fig:el_training}
\end{figure}

Fig.~\ref{fig:el_training} dissects the mechanisms at $\dev=0.50$.
With both residuals penalized, validation accuracy reaches $0.92$ in
${\sim}15$ epochs, the homeostatic violation drops by three orders of
magnitude, and $\cos(g_{\rm EL},g_{\rm BPTT})$ on $\Wrec$ saturates near
unity from epoch $5$ onwards. Bare EL, in contrast, lets $\|R\|^2$ and
$\|E\|^2$ grow as task gradients push weights off the EL-exact manifold;
homeostasis pulls them back.

\begin{wraptable}[14]{r}{0.48\linewidth}
\centering
\vspace*{-14pt}
\small
\caption{\textbf{Locality properties of HEL/EL gradient estimators}, contrasted
with the adjoint-state method (continuous-time form of the BPTT
baseline reported in our figures).
The asterisk marks locality of the phase-wise EL trace; experiments report the
equivalent compact contraction in Eq.~\eqref{eq:delta_el}.}
\label{tab:locality}
\begin{tabular}{@{}lcc@{}}
\toprule
Learning Method & Spatial & Temporal \\
\midrule
HEL~\citep{pourcelLearningLongRange2025}   & $\times$     & $\checkmark$ \\
HEL + spatial constraint~\eqref{eq:spatiotemporal_sum_sep}   & $\checkmark$ & $\checkmark$ \\
EL~\eqref{eq:delta_el}         & $\checkmark$ & $\checkmark^{*}$ \\
EL + spatial constraint~\eqref{eq:el_spatial_local_general}   & $\checkmark$ & $\checkmark^{*}$ \\
Homeostatic gradient~\eqref{eq:homeo_grad}   & $\times$     & $\checkmark$ \\
\midrule
BPTT~\citep{werbosBackpropagationTimeWhat1990}  & $\times$     & $\times$ \\
Reversible BPTT~\citep{revbp}   & $\times$     & $\checkmark$ \\
\bottomrule
\end{tabular}
\end{wraptable}

The two residuals are not equally important, as predicted by the closed forms of Eqs.~\eqref{eq:cornn_R_norm} and~\eqref{eq:cornn_E_norm} (derived in Appendix~\ref{app:cornn_residuals}).
\emph{R-ablation} matches the full loss on every metric (Fig.~\ref{fig:el_training}, purple), and
$\|R\|^2$ still vanishes, as a by-product of $\Vvel,\dampvec\to0$ (bottom left).
\emph{E-ablation} collapses to the bare-EL baseline (brown): $\Wrec$ is left unconstrained, and the surviving asymmetry
$\Wrec D_{\statecomp}-D_{\statecomp}\Wrec^{\!\top}$ (bottom middle) breaks
adjoint matching (top right). $\|E\|^2$ is therefore the
load-bearing term, and $\|R\|^2$ can be dropped at no measurable cost.

\section{Discussion}
\label{section:discussion}

This paper establishes two routes to exact temporal credit assignment in
recurrent networks. For Hamiltonian, spatio-temporally sum-separable
dynamics, HEL is exact and local in space and time (Theorem~\ref{thm:sum_sep}),
and reduces to a contrastive Hebbian rule for our Hopfield-inspired network
(Eq.~\eqref{eq:hopfield_learning_rule}); when this structure is not
built into the architecture, homeostatic
plasticity makes the network reversible and self-adjoint during training, so that EL
recovers BPTT-level
accuracy (\S\ref{subsec:results_homeostasis}).
Both HEL and EL (Table~\ref{tab:locality}) decompose into two phase-wise integrals (Eq.~\eqref{eq:hel_unified}) whose integrands
are local in space and instantaneous in time, so each synapse only ever
needs a single scalar accumulator updated in real time across the two
phases (Eq.~\eqref{eq:single_accumulator}); spatial locality holds under
spatio-temporal sum-separability for HEL and under its vector-field analogue for
EL (Appendix~\ref{app:el_locality}), both satisfied by our models.
The homeostatic gradient (Eq.~\eqref{eq:homeo_grad}) is temporally but not
spatially local: updating $\Wrec_{kl}$ requires $\Wrec_{lk}$
(Appendix~\ref{app:homeo_nonlocal}). Because the target is a symmetry constraint, it is within reach of noise-correlation mechanisms that learn feedback weights without forming a transpose~\citep{meulemansMinimizingControlCredit2022,maxLearningEfficientBackprojections2024};
adapting them to supply the reciprocal term $\Wrec_{lk}$ is the natural route to a homeostatic rule local in both space and time.

While spatial and temporal locality bring HEL and EL closer to biologically
plausible credit assignment, the Hamiltonian architecture itself is motivated by
mathematical structure rather than biological fidelity. The conjugate momentum $\momcomp_i$, the momentum-flip
involution $\invol$, and the symmetry constraint $\Wrec = \Wrec^\top$
have no established counterparts in cortical circuits.

The learning procedure, in contrast, makes two concrete demands.
The echo phase replays only the input and target streams in reverse; the state trajectory is never stored, since the dynamics regenerate it.
As sensory dimensionality is orders of magnitude below cortical
network size (${\sim}10^6$ optic-nerve
axons~\citep{jonasHumanOpticNerve1992} vs.\ $1.6\times10^{10}$ cortical neurons~\citep{azevedoEqualNumbersNeuronal2009}), this needs only a compact buffer replaying a low-dimensional sequence to a much larger network, as in complementary learning systems~\citep{kumaranWhatLearningSystems2016}; reverse
replay is observed in hippocampal place
cells~\citep{fosterReverseReplayBehavioural2006} and Hopfield sequence memories offer a storage mechanism~\citep{chaudhryLongSequenceHopfield2023}, but accurate
replay of arbitrary streams remains a central assumption of HEL and EL. Besides the global phase signal $s(t)$ of Eq.~\eqref{eq:single_accumulator}, synapses must integrate a product of pre- and postsynaptic activities over
behavioural timescales, as eligibility traces
do~\citep{gerstnerEligibilityTracesPlasticity2018,sanhuezaCaMKIINMDARComplex2013},
and the network must alternate between phases, as cortical oscillations
do~\citep{buzsakiNeuronalOscillationsCortical2004}; how $s(t)$ is delivered and timed is open.

When the theoretical assumptions hold, (H)EL matches BPTT, including its vanishing and exploding gradients. Apart from a poorly chosen nudging strength $\nudging$~\citep[App.~A.5.4]{pourcelLearningLongRange2025}, EL fails when
self-adjointness or reversibility is violated: bare EL
stays far below BPTT in Fig.~\ref{fig:el_training}, while adding homeostasis restores both conditions and BPTT-level accuracy.

Finally, the empirical scope of our results is
also limited\add{:} all experiments use single-layer architectures on compact
temporal benchmarks. Whether HEL and EL with homeostasis extend to multi-layer
networks and more challenging or naturalistic tasks is an important open
question. A stacked Hamiltonian architecture preserves spatio-temporal
sum-separability by construction, so the locality guarantees of
Theorem~\ref{thm:sum_sep} carry over, but empirical validation at scale is left
for future work.

\newpage
\begin{ack}

We thank Maxence Ernoult and Blake Richards for helpful discussions and feedback.

\textbf{Author contributions.}
A.D. proved that spatio-temporal sum-separability of the Hamiltonian guarantees gradient locality in HEL, derived the first HEL-compatible architecture with dense recurrent connectivity along with its contrastive Hebbian learning rule recovering exact BPTT gradients, and validated both empirically on Heidelberg Digits and Copy-Paste tasks. G.P. generalized HEL to EL, proved that reversibility and self-adjointness are necessary and sufficient for exact gradient recovery, introduced a homeostatic loss enabling networks to adapt into the exact-gradient regime, and validated this empirically across a range of structural asymmetries. Both authors jointly wrote the paper and cross-reviewed each other's mathematical derivations.

\textbf{Funding.}
G.P.\ work was partly funded through a European PhD grant (Marie
Skłodowska-Curie grant 860360) and internal funds of the MINDS group at
the University of Groningen (https://www.ai.rug.nl/minds/).

\textbf{Competing interests.} The authors declare no competing interests.

\textbf{Code availability.} Code to reproduce the experiments is available at \url{https://github.com/asedauphin/echo_learning}.

\end{ack}

\newpage 
\bibliographystyle{unsrtnat}
\bibliography{references}      %

\newpage
\appendix
\etocdepthtag.toc{mtappendix}
\etocsettagdepth{mtmain}{none}
\etocsettagdepth{mtappendix}{subsection}
\etocsettocstyle{\section*{Appendix contents}}{}
\tableofcontents

\newpage
\appendix
\section{Relation to prior work}
\label{app:prior_work}

\subsection{Relation to prior applications of HEL}
\label{app:prior_hel}

The system of coupled oscillators in~\citet{pourcelLearningLongRange2025} has
linear dynamics and, most importantly, is not trained. This example was used to empirically verify that the HEL gradient estimator recovers the true gradient.
\citet{pourcelLearningLongRange2025} then trained a number of hybrid systems consisting of recurrent (Hamiltonian) blocks followed by feedforward (non-Hamiltonian) elements (see their Appendix~A.4.2). The Hamiltonian RNNs are HRUs (linear or nonlinear) with diagonal-only connectivity. In these hybrid
architectures, only the RNNs were trained with HEL; the feedforward parts of the architecture were trained with backpropagation and required the storage of feedforward hidden activities along the entire trajectory, at prohibitive memory cost for a theory of learning in the brain.

The present work goes beyond these hybrid systems in two ways. (1)~A fully Hamiltonian system can be trained end-to-end to solve tasks,
removing the need for biologically implausible feedforward components. (2)~Expressivity requires the
Hamiltonian dynamics to be nonlinear and densely connected, which is precisely
what our Hopfield-like model achieves: despite its nonlinearity and dense
coupling, it is still described by a sum-separable Hamiltonian, which guarantees
the spatial and temporal locality of the learning rule
(Theorem~\ref{thm:sum_sep}).

\subsection{Relation to orthonormal RNNs}
\label{app:orthonormal_rnn}

RNNs with orthonormal recurrent connectivity~\citep{arjovskyUnitaryEvolutionRecurrent2016,henaffRecurrentOrthogonalNetworks2016}
and oscillatory Hamiltonian models are both built to keep activity from decaying
over long horizons. We make the comparison in terms of the Hamiltonian model
of Eqs.~\eqref{eq:hopfield_like_hamiltonian}--\eqref{eq:neuron_wise_hopfield_like_dynamics}
rather than the more general and harder to analyze coRNN network of
Eq.~\eqref{eq:cornn_hopfield_dynamics}.

\textbf{In the linear regime both models are banks of harmonic oscillators.} Write the
orthonormal RNN in the linear regime as $\mathbf h_{t+1}=U\mathbf h_t$ with
$U^\top U=\mathbf I$ (we write $U$ to keep it distinct from our own $\Wrec$ of
Eq.~\eqref{eq:neuron_wise_hopfield_like_dynamics}). To compare it with our
continuous-time model, view $U$ as the one-step flow map of a linear ODE, 
$\dot{\mathbf h}=A\mathbf h$ with $U=e^{A\Delta t}$.
Orthonormality of $U$ is norm conservation of that flow, and norm conservation
pins down the \emph{generator}:
\begin{equation}
    \tfrac{\mathrm d}{\mathrm dt}\|\mathbf h\|^2=2\,\mathbf h^\top\! A\mathbf h=0
    \quad\text{for all }\mathbf h
    \qquad\Longleftrightarrow\qquad
    A^\top=-A ,
    \label{eq:orth_skew_generator}
\end{equation}
i.e.\ $A$ is skew-symmetric ($U$ is orthonormal, $A$ is not). The skew
generator is why the orthonormal RNN oscillates: in the orthonormal basis formed
by the real and imaginary parts of its eigenvectors (eigenvalues
$\pm i\omega_k$), a real skew matrix is a direct sum of rotation generators,
$A=\bigoplus_k\omega_k\bigl[\begin{smallmatrix}0&1\\-1&0\end{smallmatrix}\bigr]$
(plus a zero block if $A$ is singular), and on each plane
$\dot q_k=\omega_k p_k$, $\dot p_k=-\omega_k q_k$, hence
$\ddot q_k=-\omega_k^2\,q_k$: a harmonic oscillator, \emph{two RNN units per
oscillator}.

Our model oscillates for the same reason, one change of basis away. Linearising
Eq.~\eqref{eq:neuron_wise_hopfield_like_dynamics} about the origin
($\act'\to1$, zero input and bias) gives
$\ddot{\statecomp}=-\Wrec\statecomp$, i.e.\ the Hamiltonian system
\begin{equation}
    \dot{\state}=\symp\,\grad{\state}\Ham=\symp S\,\state,\qquad
    \symp=\begin{bmatrix}0&\mathbf I\\-\mathbf I&0\end{bmatrix},\qquad
    \Ham=\tfrac12\|\momcomp\|^2+\tfrac12\statecomp^\top\! \Wrec\statecomp,\quad
    S=\mathrm{diag}(\Wrec,\mathbf I).
\end{equation}
The generator $\symp S$ is not skew as written: the antisymmetry sits in
$\symp$, the shape of the energy in $S$. But whenever the potential is confining
($\Wrec\succ0$, hence $S\succ0$), passing to \emph{energy coordinates}
$\tilde{\state}=S^{1/2}\state$, i.e.\
$(\tilde{\statecomp},\tilde{\momcomp})=(\Wrec^{1/2}\statecomp,\momcomp)$, so
named because
\begin{equation}
    \|\tilde{\state}\|^2=\statecomp^\top\! \Wrec\statecomp+\|\momcomp\|^2=2\Ham,
    \label{eq:orth_energy_coords}
\end{equation}
turns it into
\begin{equation}
    S^{1/2}\,\symp\,S^{1/2},\qquad
    \bigl(S^{1/2}\symp S^{1/2}\bigr)^{\!\top}=S^{1/2}\symp^\top S^{1/2}
    =-\,S^{1/2}\symp S^{1/2},
\end{equation}
which is skew \emph{because $\symp$ is}: the symmetric factors $S^{1/2}$ cannot
undo the antisymmetry of $\symp$. In those coordinates energy conservation
\emph{is} norm conservation (this is Eq.~\eqref{eq:orth_energy_coords} read
along a trajectory), the dynamics is again a direct sum of rotations, and the
frequencies are $\omega_k=\sqrt{\lambda_k}$ in the eigenbasis of $\Wrec$.

The two models differ in where the input enters: in our models
(Eqs.~\eqref{eq:neuron_wise_hopfield_like_dynamics}
and~\eqref{eq:cornn_hopfield_dynamics}) it forces the acceleration
$\dot{\momcomp}$, whereas in a standard RNN,
$\mathbf h_{t+1}=\sigma(U\mathbf h_t+B'\mathbf u_t)$, it forces the state
itself, i.e.\ its velocity.

\textbf{In Hamiltonian terms, the forcing difference between the two models bears on reversibility.}
We do not have a full characterisation of what separates the two kinds of
forcing in general; what we can justify here is why the distinction matters for
HEL, in the simplest setting. HEL requires $\Ham$ to be invariant under the
momentum flip $(\statecomp,\momcomp)\mapsto(\statecomp,-\momcomp)$, i.e.\
\emph{even in the momenta} (condition~(ii) of Section~\ref{section:background},
required for the HEL gradient theorem, Theorem~3.1
of~\citet{pourcelLearningLongRange2025}). Keeping everything linear, with
recurrence $\Wrec$, the two forcings compare as follows.

\emph{Input on the acceleration (our Hamiltonian model,
Eqs.~\eqref{eq:hopfield_like_hamiltonian}--\eqref{eq:neuron_wise_hopfield_like_dynamics},
linearised for simplicity):}
$\ddot{\statecomp}=-\Wrec\statecomp-\Binp\inp$, i.e.\
$\Ham=\tfrac12\|\momcomp\|^2+\tfrac12\statecomp^\top\! \Wrec\statecomp
+\statecomp^\top\! \Binp\inp$. The input enters through the potential, so $\Ham$
stays even in $\momcomp$ and the required invariance holds: flip the velocities
and the same synapses retrace the trajectory under the input replayed backward.

\emph{Input on the velocity:} if the input instead couples to the momenta,
$\Ham=\tfrac12\|\momcomp\|^2+\tfrac12\statecomp^\top\! \Wrec\statecomp
-\momcomp^\top\! \Binp\inp$, so that it drives the velocity,
$\dot{\statecomp}=\momcomp-\Binp\inp$, the coupling term
$\momcomp^\top\! \Binp\inp$ is \emph{odd} under the flip and the required invariance fails.

In this linear picture, the forcing difference is
thus what decides, for the momentum-flip involution, whether the echo retraces: potential forcing (coRNN-type) keeps the invariance HEL requires, while momentum forcing, the Hamiltonian analogue of a standard RNN's velocity forcing, breaks it.

\subsection{Comparison with other biologically plausible learning algorithms}
\label{app:bio_comparison}

We compare HEL and EL with other biologically plausible approximations of
gradient descent along six criteria:
\begin{enumerate}[label=C\arabic*., leftmargin=*, itemsep=1pt]
\item \textbf{Temporal}: Does the method enable temporal credit assignment? Can
it handle dynamic data?
\item \textbf{Memory}: Does the method avoid extensive memory
(growing with the product $N_T\,n$ of the sequence length and the number of
neurons, as the activity trajectory stored by BPTT, or with $n^3$, as the
sensitivity tensor carried by RTRL; see App.~\ref{app:complexity})?
\item \textbf{Computational cost}:  Is the method cheap to implement? For example, RTRL updates its sensitivity tensor at $O(n^4)$ per time step (App.~\ref{app:complexity}), and the equilibrium states of equilibrium models are not an explicit function of the inputs and require costly root-finding algorithms, which yield a convergence time scaling superlinearly with network size.
\item \textbf{Exact gradient}: Does the method recover the true gradient? (as opposed to being an approximation with no theoretical guarantees nor empirical validation of the alignment with the loss gradient)
\item \textbf{Spatial locality}: Does the method enable learning from quantities
directly available at the synapse?
\item \textbf{Dynamics-free}: Does the method apply to any dynamics? (or does it
require a specific form of the dynamics, e.g.\ energy-based model,
Hamiltonian\ldots)
\end{enumerate}

Table~\ref{tab:bio_comparison} summarises the comparison.

\begin{table}[h]
\centering
\small
\caption{\textbf{Comparison of major learning algorithms across the six
criteria (C1--C6).}
($\dagger$)~Spatially local when the Hamiltonian is spatio-temporally
sum-separable (Theorem~\ref{thm:sum_sep}) or, for EL, when $F$ admits the
corresponding local parametrisation (App.~\ref{app:el_cornn_locality}); see
Table~\ref{tab:locality}.
($\ast$)~The homeostatic gradient in EL + homeo is not spatially local, but
we hope we can make it local using perturbations
(App.~\ref{app:homeo_nonlocal} and \S\ref{section:discussion}).
($\ddagger$)~Exact once homeostasis has brought $F$ onto the manifold where
conditions~\eqref{eq:self_adjoint}--\eqref{eq:reversibility} hold, which
constrains the dynamics; in practice these conditions are met only approximately
(Fig.~\ref{fig:el_training}).}
\label{tab:bio_comparison}
\begin{tabular}{@{}lcccccc@{}}
\toprule
Algorithm & C1 time & C2 mem. & C3 cost & C4 grad. & C5 loc. & C6 dyn. \\
\midrule
BPTT~\citep{werbosBackpropagationTimeWhat1990}
  & $\checkmark$ & $\times$ & $\checkmark$ & $\checkmark$ & $\times$ & $\checkmark$ \\
RTRL~\citep{williamsLearningAlgorithmContinually1989}
  & $\checkmark$ & $\times$ & $\times$ & $\checkmark$ & $\times$ & $\checkmark$ \\
Equilibrium Prop.~\citep{scellierEquilibriumPropagationBridging2017}
  & $\times$ & $\checkmark$ & $\times$ & $\checkmark$ & $\checkmark$ & $\times$ \\
E-prop~\citep{bellecSolutionLearningDilemma2020}
  & $\checkmark$ & $\checkmark$ & $\checkmark$ & $\times$ & $\checkmark$ & $\checkmark$ \\
GLE~\citep{ellenbergerBackpropagationSpaceTime2025}
  & $\checkmark$ & $\checkmark$ & $\checkmark$ & $\times$ & $\checkmark$ & $\times$ \\
ModProp~\citep{liuBiologicallyplausibleBackpropagationArbitrary2022}
  & $\checkmark$ & $\checkmark$ & $\checkmark$ & $\times$ & $\checkmark$ & $\times$ \\
FORCE~\citep{sussilloGeneratingCoherentPatterns2009}
  & $\checkmark$ & $\checkmark$ & $\checkmark$ & $\times$ & $\times$ & $\checkmark$ \\
\textbf{HEL}
  & $\checkmark$ & $\checkmark$ & $\checkmark$ & $\checkmark$ & $\checkmark^{\dagger}$ & $\times$ \\
\textbf{EL}
  & $\checkmark$ & $\checkmark$ & $\checkmark$ & $\times$ & $\checkmark$$^{\dagger}$ & $\checkmark$ \\
\textbf{EL + homeo}
  & $\checkmark$ & $\checkmark$ & $\checkmark$ & $\checkmark^{\ddagger}$ & $\times^{\ast}$ & $\times$ \\
\bottomrule
\end{tabular}
\end{table}

Among the methods for memory-efficient temporal credit assignment (e-prop,
GLE, ModProp, FORCE), HEL and EL + homeo are the only ones to recover the exact
gradients (shown theoretically and tested empirically,
Fig.~\ref{fig:bioplausible_training_methods}c and Fig.~\ref{fig:el_training},
top right). This is possible because the dynamics are constrained:
to be Hamiltonian and reversible in HEL, to meet
conditions~\eqref{eq:self_adjoint}--\eqref{eq:reversibility} in EL.
We also note that the other methods (e-prop, GLE, ModProp, FORCE) are
``online'', requiring a single phase for learning. So (H)EL shows that
assuming a secondary phase (echo phase) re-using the same brain circuits
can be a unique opportunity to recover the exact loss gradient. Additionally,
this offline computation is reminiscent of hippocampal backward replay,
which is both offline and backward (\S\ref{section:discussion}).
\section{Hamiltonian Echo Learning}
\label{app:hel}

\textbf{Notation.} Throughout the appendix, for a scalar function $f$, $\grad{\mathbf a}f$ denotes
its gradient (a column vector) with respect to the argument $\mathbf a$, the
other arguments being held fixed; for a vector-valued function $\mathbf f$,
$\partial_{\mathbf a}\mathbf f$ denotes its Jacobian. For a scalar argument
$a$, $\partial f/\partial a$ and $\mathrm{d}f/\mathrm{d}a$ are the usual
partial and total derivatives.

\subsection{Two-phase and symmetric HEL estimators}
\label{sec:appendix_hel_two_run}

For pedagogical clarity, the main text writes HEL as a forward difference
between a single nudged echo and the inference trajectory used as a baseline
(Eq.~\eqref{eq:delta_hel}). The original RHEL formulation
of~\citet{pourcelLearningLongRange2025} instead contrasts two oppositely
nudged echoes $\state^e(t,+\nudging)$ and $\state^e(t,-\nudging)$ in a
centered finite difference. We collect both forms here, show that they
estimate the same $\nudging$-derivative as $\nudging\to 0$, and note that all
reported experiments use the symmetric two-echo implementation.

\textbf{The two estimators.} With $G(\nudging) :=
\grad{\params}\Ham[\state^e(t,\nudging),\params,\inp(-t)]$ and the inference
baseline $G_{\rm inf}:=\grad{\params}\Ham[\state(-t),\params,\inp(-t)]$, the
single-echo, two-phase estimator used in the main text reads
\begin{equation}
    \hel_{\params}(t,\nudging)
    \;=\; -\frac{1}{\nudging}\bigl[G(+\nudging) - G_{\rm inf}\bigr],
    \label{eq:hel_two_phase_appendix}
\end{equation}
while the original RHEL symmetric estimator
of~\citep[Eq.~7]{pourcelLearningLongRange2025} reads
\begin{equation}
    \Delta^{\mathrm{HEL,sym}}_{\params}(t,\nudging)
    \;:=\; -\frac{1}{2\nudging}
    \bigl[G(+\nudging) - G(-\nudging)\bigr].
    \label{eq:hel_symmetric}
\end{equation}

\textbf{Equivalence of the inference baseline and the free echo.}
Reversibility (condition~(ii) in \S\ref{section:background}) gives the
retracing identity $\state^e(t,0)=\invol\,\state(-t)$, and
$\invol$-invariance of $\Ham$ implies $\invol$-invariance of
$\grad{\params}\Ham$. Hence
\begin{equation}
    G(0)
    \;=\; \grad{\params}\Ham[\invol\,\state(-t),\params,\inp(-t)]
    \;=\; \grad{\params}\Ham[\state(-t),\params,\inp(-t)]
    \;=\; G_{\rm inf}.
    \label{eq:hel_baseline_identity}
\end{equation}
The inference trajectory therefore acts as a physical realization of the free
echo at $\nudging=0$: replaying the inference trace and reading
$\grad{\params}\Ham$ along it is equivalent to running the free echo and
reading $\grad{\params}\Ham$ there, but at no additional simulation cost.

\textbf{Equivalence in the $\nudging\to 0$ limit.}
Taylor-expanding $G$ around $\nudging=0$,
$G(\pm\nudging) = G(0) \pm \nudging\,G'(0) + \tfrac{1}{2}\nudging^2 G''(0) +
\mathcal{O}(\nudging^3)$, and using
Eq.~\eqref{eq:hel_baseline_identity} gives
\begin{align}
    \hel_{\params}(t,\nudging)
    &= -\frac{G(+\nudging)-G(0)}{\nudging}
    \;=\; -G'(0) + \mathcal{O}(\nudging),
    \label{eq:hel_two_phase_expansion}\\
    \Delta^{\mathrm{HEL,sym}}_{\params}(t,\nudging)
    &= -\frac{G(+\nudging)-G(-\nudging)}{2\nudging}
    \;=\; -G'(0) + \mathcal{O}(\nudging^2).
    \label{eq:hel_symmetric_expansion}
\end{align}
Both estimators converge to the same $\nudging$-derivative
$-G'(0) = -\partial_{\nudging}\grad{\params}\Ham[\state^e(t,\nudging),\params,
\inp(-t)]\big|_{\nudging=0}$ that is contracted with the adjoint in
Theorem~3.1 of~\citep{pourcelLearningLongRange2025}. The symmetric form has
the smaller $\mathcal{O}(\nudging^2)$ leading bias at finite $\nudging$, which
is the standard motivation for centered finite differences.

\textbf{What we use in this paper.}
We adopt the single-echo, two-phase form of Eq.~\eqref{eq:delta_hel} in the
main text because (a) it makes the inference--versus--echo contrast and the
spatio-temporal locality argument of Theorem~\ref{thm:sum_sep} most
transparent and (b) it generalizes verbatim to EL beyond the Hamiltonian
regime, where the inference trajectory plays the same role of proxy for the free echo via the retracing identity $\state^e(t,0)=\invol\,\state(-t)$
(Theorem~\ref{thm:gel_exactness}). The implementation used for all reported
experiments instead follows the original RHEL convention: it runs two
oppositely nudged echoes in parallel and accumulates
$\Delta^{\mathrm{HEL,sym}}_{\params}$. By
Eqs.~\eqref{eq:hel_baseline_identity}--\eqref{eq:hel_symmetric_expansion},
the two implementations differ only at $\mathcal{O}(\nudging)$ in the
finite-$\nudging$ bias and are exactly equivalent in the $\nudging\to 0$
limit relevant to the gradient theorems of \S\ref{section:model}.

\subsection{Proof of Theorem~\ref{thm:sum_sep}}
\label{app:sum_sep_proof}

\begin{proof}
The change of variables $s=-t$ on the inference contribution in
Eq.~\eqref{eq:delta_hel} writes the HEL gradient theorem in wall-clock form:
\begin{equation}
    \frac{\mathrm{d}\Loss}{\mathrm{d}\params}
    =
    \lim_{\nudging\to0}\frac{1}{\nudging}\!\left[
    \int_{-T}^{0}\!\!
    \partial_{\params}\Ham[\state(t),\params,\inp(t)]\,\mathrm{d}t
    \;-\;
    \int_{0}^{T}\!\!
    \partial_{\params}\Ham[\state^e(t,\nudging),\params,\inp(-t)]\,\mathrm{d}t
    \right].
    \label{eq:hel_wallclock}
\end{equation}
By spatio-temporal sum-separability,
\[
    \Ham[\state(t),\params,\inp(t)]
    =
    \Ham_0[\state(t),\inp(t)]
    +
    \sum_j \Ham_j[\mathcal{I}_j(t),\param_j],
\]
where $\Ham_0$ is independent of the trainable parameters and each summand
$\Ham_j$ depends only on its own parameter $\param_j$. Therefore
$\partial_{\param_k}\Ham = \partial_{\param_k}\Ham_k[\mathcal{I}_k(t),\param_k]$,
and substituting into Eq.~\eqref{eq:hel_wallclock} yields
Eq.~\eqref{eq:hel_unified}. Each integrand depends only on variables at the
site of $\param_k$ at the current time (spatial and instantaneous-in-time
locality); the only cross-time operation is its accumulation into a single
scalar across the two phases.
\end{proof}

\section{Echo Learning}
\label{app:el}

\subsection{Proof of Theorem~\ref{thm:gel_exactness}}
\label{app:gel_exactness_proof}

Throughout, $\state(t)$ denotes the inference state along the inference trajectory  $\{\state(t)\}_{t\in [-T, 0]}$ defined by Eq.~\eqref{eq:general_dynamics}, and $\{\invol\,\state(t)\}_{t\in [-T, 0]}$ its involuted trajectory, with $\invol^2= \mathbf{I}$.
We assume a loss $\loss$ compatible with the involution $\invol$:
\begin{equation}
\forall t \in [-T, 0], \quad
    \grad{\state}\loss[\invol\,\state(t),t]=\grad{\state}\loss[\state(t),t]
    \label{eq:loss_involution_compat}
\end{equation}
We denote $\state^e(t,0)$ for $t\in [0, T]$ the free echo (the $\nudging=0$ solution of Eq.~\eqref{eq:echo_general}).

First we show that condition (ii) implies (a) $\state^e(t,0)=\invol\,\state(-t)$ for $t\in[0,T]$.
Since $\invol$ is constant, differentiating $\invol\,\state(-t)$ and using
Eq.~\eqref{eq:general_dynamics} at $-t$ followed by condition~(ii),
Eq.~\eqref{eq:reversibility}, gives
\begin{equation}
    \tfrac{\mathrm{d}}{\mathrm{d}t}\bigl[\invol\,\state(-t)\bigr]
    = -\invol\,F[\state(-t),\params,\inp(-t)]
    \overset{\text{(ii)}}{=} F[\invol\,\state(-t),\params,\inp(-t)], 
    \quad \text{for } t \in [0, T]
    \label{eq:involuted_deriv}
\end{equation}

Thus $\invol\,\state(-t)$ solves Eq.~\eqref{eq:echo_general} with $\nudging=0$,
and shares its initial condition $\state^e(0,0)=\invol\,\state(0)$. By
uniqueness of ODE solutions, $\state^e(t,0)=\invol\,\state(-t)$ for all
$t\in[0,T]$.

We now show that conditions~(ii) and~(i) imply
(b)~$\readmat\,\contrdispl(t,\nudging)\to\adj(t)$ as $\nudging\to0$. Since $F$ and $\loss$ are smooth, $\state^e(t,\nudging)$ is continuously
differentiable in $\nudging$, and $\partial_\nudging\state^e$ solves
Eq.~\eqref{eq:echo_general} differentiated in $\nudging$. Hence the infinitesimal
echo displacement of Eq.~\eqref{eq:contrastive_displacement},
$\delta_0(t):=\lim_{\nudging\to0}\contrdispl(t,\nudging)
=\partial_{\nudging}\state^e(t,\nudging)\big|_{\nudging=0}$, exists, with
$\delta_0(0)=0$ since the initial condition $\invol\,\state(0)$ does not depend
on $\nudging$. The nudging
in Eq.~\eqref{eq:echo_general} is the product of $\nudging$
and the $\nudging$-dependent function
$g(t,\nudging):=\readmat^{-1}\grad{\state}\loss[\state^e(t,\nudging),-t]$.
Differentiating Eq.~\eqref{eq:echo_general} in $\nudging$ therefore applies the
product rule to that term, yielding $g+\nudging\,\partial_\nudging g$ alongside
the chain-rule Jacobian term:
\begin{equation}
    \tfrac{\mathrm d}{\mathrm dt}\,\partial_{\nudging}\state^e(t,\nudging)
    =
    \JacFe[\state^e(t,\nudging),\params,\inp(-t)]\,\partial_{\nudging}\state^e(t,\nudging)
    + g(t,\nudging)
    + \nudging\,\partial_{\nudging}g(t,\nudging),
    \quad \text{for } t \in [0, T]
    \label{eq:echo_diff_full}
\end{equation}
At $\nudging=0$ the term $\nudging\,\partial_\nudging g$ vanishes. By~(a),
$\state^e(t,0)=\invol\,\state(-t)$, so the Jacobian is evaluated at
$\invol\,\state(-t)$ and
$g(t,0)=\readmat^{-1}\grad{\state}\loss[\invol\,\state(-t),-t]$, which equals
$\readmat^{-1}\grad{\state}\loss[\state(-t),-t]$ by
Eq.~\eqref{eq:loss_involution_compat}. Hence
\begin{equation}
\begin{split}
    \underbrace{\tfrac{\mathrm d}{\mathrm dt}\,\partial_{\nudging}\state^e(t,\nudging)\big|_{\nudging=0}}_{=\,\dot{\delta}_0(t)}
    ={}&
    \JacF[\invol\,\state(-t),\params,\inp(-t)]\,\underbrace{\partial_{\nudging}\state^e(t,\nudging)\big|_{\nudging=0}}_{=\,\delta_0(t)}\\
    &+ \readmat^{-1}\grad{\state}\loss[\state(-t),-t],
    \qquad \delta_0(0)=0.
\end{split}
    \label{eq:delta0_ode}
\end{equation}

After multiplying by $\readmat$ and writing $\mathbf{y}(t):=\readmat\,\delta_0(t)$,
\begin{equation}
    \dot{\mathbf{y}}(t)
    =
    \bigl(\readmat\,\JacF[\invol\,\state(-t),\params,\inp(-t)]\readmat^{-1}\bigr)
    \mathbf{y}(t)
    + \grad{\state}\loss[\state(-t),-t],
    \qquad \mathbf{y}(0)=0.
    \label{eq:y_ode}
\end{equation}

Condition~(i), Eq.~\eqref{eq:self_adjoint}, at time $-t$ reads
$\readmat\,\JacF[\invol\,\state(-t),\params,\inp(-t)]
=\JacF[\state(-t),\params,\inp(-t)]^{\!\top}\readmat$. Multiplying on the right
by $\readmat^{-1}$ shows that the matrix in Eq.~\eqref{eq:y_ode} is
$\JacF[\state(-t),\params,\inp(-t)]^{\!\top}$. So Eq.~\eqref{eq:y_ode} is the
adjoint ODE, Eq.~\eqref{eq:adjoint}: same matrix, same forcing, same zero initial
condition. By uniqueness, $\readmat\,\delta_0(t)=\adj(t)$ on $[0,T]$. Plugging
this into the EL estimator, Eqs.~\eqref{eq:delta_el} and~\eqref{eq:el}, gives
the true gradient as computed by the adjoint state method, Eq.~\eqref{eq:adjoint_param_grad}.

\textbf{Converse: exactness of Eq.~\eqref{eq:el} $\Rightarrow$ (i) and (ii).}
Write $\bar{\state}^e(t):=\state^e(t,0)$, $t\in[0,T]$, for the free echo.

We assume exactness, that is, the converse hypothesis of Theorem~\ref{thm:gel_exactness}:
Eq.~\eqref{eq:el} holds for every
\emph{admissible} loss, i.e.\ every smooth loss compatible with the involution
in the sense of Eq.~\eqref{eq:loss_involution_compat}, and for every smooth,
possibly time-dependent, parameterization of $F$.
The proof has four steps: Step~0 turns exactness into a pointwise identity,
Step~1 constructs a family of admissible losses localized near the free
echo, Eq.~\eqref{eq:conv_probe_loss}, to derive the retracing property, Step~2 reads off condition~(ii),
and Step~3 uses linear losses to obtain condition~(i).

\emph{Step 0: from the integrated identity to a pointwise one.}
Here we allow the vector field an explicit time argument,
$F[\state,\params,\inp,t]$; the echo phase evaluates it at $-t$, exactly as it
does the input. Fix any continuous function $\mathbf{w}:[-T,0]\to\mathbb{R}^n$
and add one scalar parameter $\vartheta$ to the vector field,
\begin{equation}
    \tilde F[\state,(\params,\vartheta),\inp(s),s]
    := F[\state,\params,\inp(s),s]+\vartheta\,\mathbf{w}(s),
    \qquad \text{evaluated at } \vartheta=0 .
    \label{eq:conv_test_param}
\end{equation}
At $\vartheta=0$ nothing changes: the inference trajectory, the free echo,
$\delta_0$ and $\adj$ are those of the original system. The only new object is
the state-independent parameter Jacobian $\partial_\vartheta\tilde F=\mathbf{w}(s)$.
For $\vartheta$, the true gradient, Eq.~\eqref{eq:adjoint_param_grad}, is
$\int_0^T\mathbf{w}(-t)^{\!\top}\adj(t)\,\mathrm{d}t$, while the EL estimate,
Eqs.~\eqref{eq:el}--\eqref{eq:delta_el}, is
$\int_0^T\mathbf{w}(-t)^{\!\top}\readmat\,\delta_0(t)\,\mathrm{d}t$. Exactness
in $\vartheta$ therefore reads
$\int_0^T\mathbf{w}(-t)^{\!\top}\bigl(\readmat\,\delta_0(t)-\adj(t)\bigr)\mathrm{d}t=0$
for every continuous $\mathbf{w}$. By the fundamental lemma of the calculus of
variations,
\begin{equation}
    \readmat\,\delta_0(t)=\adj(t),
    \qquad t\in[0,T],\quad\text{for every admissible loss.}
    \label{eq:conv_pointwise}
\end{equation}

Note that we cannot use \emph{retracing}, i.e.\
(a) of Theorem~\ref{thm:gel_exactness}, $\state^e(t,0)=\invol\,\state(-t)$,
which follows from~(ii): the free echo $\bar{\state}^e(t)$ may differ from the
involuted inference state $\invol\,\state(-t)$. Eq.~\eqref{eq:echo_diff_full}
still holds, since it uses neither (i) nor~(ii). At $\nudging=0$, keeping the
Jacobian and the loss gradient at $\bar{\state}^e(t)$,
$\mathbf{y}:=\readmat\,\delta_0$ and $\adj$ solve
\begin{equation}
    \dot{\mathbf{y}}=A^e(t)\,\mathbf{y}+\grad{\state}\loss[\bar{\state}^e(t),-t],
    \qquad
    \dot{\adj}=A(t)\,\adj+\grad{\state}\loss[\state(-t),-t],
    \qquad
    \mathbf{y}(0)=\adj(0)=0,
    \label{eq:conv_odes}
\end{equation}
with $A^e(t):=\readmat\,\JacF[\bar{\state}^e(t),\params,\inp(-t)]\,\readmat^{-1}$
(transport along the \emph{free echo}) and
$A(t):=\JacF[\state(-t),\params,\inp(-t)]^{\!\top}$ (adjoint transport along the
\emph{inference trajectory}).

\emph{Step 1: exactness forces the free echo to retrace the involuted inference
trajectory.}
Let $U:=\{t\in(0,T]:\bar{\state}^e(t)\neq\invol\,\state(-t)\}$, open by
continuity, with $0\notin U$ since $\bar{\state}^e(0)=\invol\,\state(0)$.
Suppose $U\neq\emptyset$, fix $t_0\in U$ and write $\mathbf{p}:=\bar{\state}^e(t_0)$;
assume first $\mathbf{p}\neq\state(-t_0)$. Then $\mathbf{p}$ differs from both
the inference state and the involuted inference state at $-t_0$, so by
continuity there are $\tau,r>0$ such that the two arcs
$\{\state(s):s\in W\}$ and $\{\invol\,\state(s):s\in W\}$, with
$W:=[-t_0-\tau,-t_0+\tau]\cap[-T,0]$, stay at distance at least $2r$ from
$\mathbf{p}$. Probe with a loss that lives in that gap: for
$\boldsymbol{\xi}\neq0$,
\begin{equation}
    \loss[\state,s]:=\varphi(s)\,\chi(\state)\,\boldsymbol{\xi}^{\!\top}(\state-\mathbf{p}),
    \label{eq:conv_probe_loss}
\end{equation}
with $\varphi$ smooth, supported in $W$, $\varphi(-t_0)=1$, and $\chi$ a smooth
cutoff equal to $1$ on $B(\mathbf{p},r/2)$ and to $0$ outside $B(\mathbf{p},r)$;
so $\grad{\state}\loss[\mathbf{p},-t_0]=\boldsymbol{\xi}$. This loss is
admissible: for $s\notin W$, $\varphi(s)=0$ and
$\grad{\state}\loss[\,\cdot\,,s]\equiv0$; for $s\in W$, $\chi$ vanishes
identically in a neighbourhood of both arcs, so
$\grad{\state}\loss[\state(s),s]=\grad{\state}\loss[\invol\,\state(s),s]=0$ and
Eq.~\eqref{eq:loss_involution_compat} holds with both sides zero.
Its \emph{adjoint} forcing $\grad{\state}\loss[\state(-t),-t]$ vanishes for
every $t$, so $\adj\equiv0$ by Eq.~\eqref{eq:adjoint}. By
Eq.~\eqref{eq:conv_pointwise}, $\mathbf{y}\equiv0$, hence
$\dot{\mathbf{y}}\equiv0$, and the first equation of Eq.~\eqref{eq:conv_odes}
collapses to
\begin{equation}
    \grad{\state}\loss[\bar{\state}^e(t),-t]=0,
    \qquad t\in[0,T],
    \label{eq:conv_echo_forcing}
\end{equation}
which fails at $t_0$, where the left side is $\boldsymbol{\xi}\neq0$. A loss
supported where only the free echo goes is invisible to the adjoint $\adj$ but
visible to the read displacement $\readmat\,\delta_0$; exactness,
Eq.~\eqref{eq:conv_pointwise}, forbids it.

Only $\mathbf{p}=\state(-t_0)$ remains, i.e.\ $\bar{\state}^e(t)=\state(-t)$ on
$U$: the echo would retrace the inference trajectory \emph{without} the
involution. Differentiating that identity on a connected component $(t_a,t_b)$
of $U$, with Eq.~\eqref{eq:echo_general} at $\nudging=0$ on the left and
Eq.~\eqref{eq:general_dynamics} at $-t$ on the right (same input $\inp(-t)$),
gives $F[\state(-t),\params,\inp(-t)]=-F[\state(-t),\params,\inp(-t)]$, i.e.\
the velocity vanishes on the corresponding inference window and both curves
are constant there, equal to some $\state_\star$. At the left endpoint
$t_a\notin U$, continuity gives
$\state_\star=\state(-t_a)=\bar{\state}^e(t_a)=\invol\,\state(-t_a)=\invol\,\state_\star$,
so $\invol\,\state(-t)=\invol\,\state_\star=\state_\star=\bar{\state}^e(t)$ on
the whole component, contradicting its membership in $U$. This closes the
degenerate stalling case without any genericity assumption. Hence
$U=\emptyset$:
\begin{equation}
    \bar{\state}^e(t)=\invol\,\state(-t),
    \qquad t\in[0,T].
    \label{eq:conv_retrace}
\end{equation}

\emph{Step 2: retracing gives condition~(ii).}
Differentiate Eq.~\eqref{eq:conv_retrace} in $t$ (one-sided at the endpoints),
with Eq.~\eqref{eq:echo_general} at $\nudging=0$ on the left and
Eq.~\eqref{eq:general_dynamics} on the right:
\begin{equation}
    F[\invol\,\state(-t),\params,\inp(-t)]
    =\tfrac{\mathrm{d}}{\mathrm{d}t}\bigl[\invol\,\state(-t)\bigr]
    =-\invol\,F[\state(-t),\params,\inp(-t)],
    \label{eq:conv_reversibility}
\end{equation}
which is condition~(ii), Eq.~\eqref{eq:reversibility}, at every point of the
inference trajectory (as $t$ runs over $[0,T]$, $-t$ covers $[-T,0]$). This is
the retracing conclusion~(a) of the direct implication read backwards.

\emph{Step 3: the two generators agree, giving condition~(i).}
By Eq.~\eqref{eq:conv_retrace}, the echo transport is now anchored on the
involuted inference trajectory,
$A^e(t)=\readmat\,\JacF[\invol\,\state(-t),\params,\inp(-t)]\,\readmat^{-1}$.
Probe with losses \emph{linear} in the state, $\loss[\state,s]=\mathbf{c}(s)^{\!\top}\state$
for a continuous $\mathbf{c}$: their gradient $\mathbf{c}(s)$ does not depend
on the state, so Eq.~\eqref{eq:loss_involution_compat} holds trivially and
both systems in Eq.~\eqref{eq:conv_odes} receive the \emph{identical} forcing
$\mathbf{c}(-t)$. The two linear input--output systems of
Eq.~\eqref{eq:conv_odes} are thus driven by the same input, and
Eq.~\eqref{eq:conv_pointwise} says they have the same response. Given any
smooth $\adj^\ast$ with $\adj^\ast(0)=0$, the choice
$\mathbf{c}(-t):=\dot{\adj}^\ast(t)-A(t)\,\adj^\ast(t)$ realizes $\adj=\adj^\ast$,
and Eq.~\eqref{eq:conv_pointwise} gives $\mathbf{y}=\adj^\ast$ as well;
subtracting the two equations of Eq.~\eqref{eq:conv_odes} along this common
solution leaves
\begin{equation}
    \bigl(A^e(t)-A(t)\bigr)\,\adj^\ast(t)=0 .
    \label{eq:conv_generators}
\end{equation}
For any $\hat t\in(0,T]$ and any $\boldsymbol{\xi}\in\mathbb{R}^n$, the choice
$\adj^\ast(t)=(t/\hat t)\,\boldsymbol{\xi}$ is admissible in
Eq.~\eqref{eq:conv_generators} and gives
$\bigl(A^e(\hat t)-A(\hat t)\bigr)\boldsymbol{\xi}=0$; as $\boldsymbol{\xi}$ is
arbitrary, $A^e(\hat t)=A(\hat t)$, and by continuity also at $\hat t=0$.
Right-multiplying $A^e=A$ by $\readmat$ gives
\begin{equation}
    \readmat\,\JacF[\invol\,\state(-t),\params,\inp(-t)]
    =\JacF[\state(-t),\params,\inp(-t)]^{\!\top}\readmat,
    \qquad t\in[0,T],
    \label{eq:conv_self_adjoint}
\end{equation}
i.e.\ condition~(i), Eq.~\eqref{eq:self_adjoint}, along the inference
trajectory.

\subsection{Choosing the involution and the reading matrix }
\label{app:K_Lambda}

In all reported experiments, both $\invol$ and $\readmat$ are fixed by hand.
The framework formally permits other choices, but those choices are not
arbitrary: in particular, we show below that (1)~not all pairs are valid,
and (2)~different systems require different pairs. 

\paragraph{(1) Not all pairs are valid.}
The identity reading matrix, for instance, collapses the admissible
connectivity to a degenerate set. Consider the coRNN of
Eq.~\eqref{eq:cornn_hopfield_dynamics} reduced to its recurrent term,
$\dot{\state}=\mom$, $\dot{\mom}=\Wrec\act(\state)$, whose Jacobian is
$\JacF=\bigl(\begin{smallmatrix}0&\mathbf I\\ \Wrec\mathbf D_{\state}&0\end{smallmatrix}\bigr)$
with $\mathbf D_{\state}=\mathrm{diag}(\act'(\state))$. With
$\readmat=\mathbf I$, Eq.~\eqref{eq:self_adjoint} becomes
$\JacF=\JacF^{\top}$, and matching the off-diagonal blocks gives
$\Wrec\mathbf D_{\state}=\mathbf I$. In the linear regime
($\act'(\state)=1$), this constraint becomes $\Wrec=\mathbf I$:
$n$ decoupled units with no trainable coupling. With
$\readmat=\bigl(\begin{smallmatrix}0&\mathbf I\\ \mathbf I&0\end{smallmatrix}\bigr)$
instead, Eq.~\eqref{eq:self_adjoint} only requires $\Wrec\mathbf D_{\state}$ to be symmetric, which leaves $\Wrec$ dense and trainable (see
Appendix~\ref{app:cornn_residuals} for the full derivation).

\paragraph{(2) Different systems require different pairs.}
A natural follow-up is whether one non-trivial pair could then be fixed once
and for all. It cannot: the pair that works for the coRNN is itself degenerate
on other biologically motivated dynamics. In particular, consider the
excitatory/inhibitory brain model of~\citet{aitchisonHamiltonianBrainEfficient2016},
with two populations of equal size $\state=(\state_E,\state_I)$ under a
parametrisation that obeys Dale's law (non-negative weight blocks):
$F[\state,\params,\inp]=-\state+\mathcal W\state$, with
$\mathcal W:=\bigl(\begin{smallmatrix} W^{EE} & -W^{EI}\\ W^{IE} & -W^{II}\end{smallmatrix}\bigr)$.
In that example, using
$\invol=\bigl(\begin{smallmatrix}\mathbf I&0\\ 0&-\mathbf I\end{smallmatrix}\bigr)$
in Eq.~\eqref{eq:reversibility} leads to $W^{EE}=\mathbf I$ and
$W^{II}=-\mathbf I$, which directly violates Dale's law.

\emph{A different involution, however, yields a family compatible with the
constraint.} Taking
$\invol'=\bigl(\begin{smallmatrix}\mathbf I&0\\ 2\mathbf I&-\mathbf I\end{smallmatrix}\bigr)$
with $R[\state,\params]=0$ (Eq.~\eqref{eq:residual_R}) leads to
$W^{EE}=W^{EI}+\mathbf I$ and $W^{II}=W^{EI}-\mathbf I$. Adding
$\readmat'=\bigl(\begin{smallmatrix}-2\mathbf I&\mathbf I\\ \mathbf I&0\end{smallmatrix}\bigr)$
and setting $E[\state,\params]=0$ (Eq.~\eqref{eq:residual_E}) further requires
$W^{IE}$ and $W^{EE}$ to be symmetric. Note that we took a linear E/I model for
readability, but this model can also be made nonlinear:
$F[\state,\params,\inp]=-\state+\act(\mathcal W\state)$.

Taken together (Table~\ref{tab:K_Lambda}), these examples show that
$(\invol,\readmat)$ constrain the dynamics of the system, in ways that can
render those dynamics biologically implausible. Along the way, we have also
worked out that the EL constraints are compatible with E/I models, and hence
provided a further example of how EL can be applied to biologically plausible
systems.

\begin{table}[h]
\centering
\small
\caption{\textbf{The admissible $(\invol,\readmat)$ pairs are dictated by the
system.} One row per case worked out above. A dash in the $\readmat$ column
means the pair already fails on Eq.~\eqref{eq:reversibility}, before the reading matrix enters. We list only the constraints each pair imposes on the connectivity; the learning rules they induce are outside the scope of this appendix.}
\label{tab:K_Lambda}
\begin{tabular}{@{}lllp{0.5\linewidth}@{}}
\toprule
System & $\invol$ & $\readmat$ & Consequence of Eqs.~\eqref{eq:self_adjoint}--\eqref{eq:reversibility}\\
\midrule
coRNN & $\bigl(\begin{smallmatrix}\mathbf I&0\\ 0&-\mathbf I\end{smallmatrix}\bigr)$ & $\mathbf I$
  & Eq.~\eqref{eq:self_adjoint} forces $\Wrec\mathbf D_{\state}=\mathbf I$, i.e.\ $\Wrec=\mathbf I$ to first order: $n$ decoupled, untrainable units.\\[2pt]
coRNN & $\bigl(\begin{smallmatrix}\mathbf I&0\\ 0&-\mathbf I\end{smallmatrix}\bigr)$
  & $\bigl(\begin{smallmatrix}0&\mathbf I\\ \mathbf I&0\end{smallmatrix}\bigr)$
  & Eq.~\eqref{eq:self_adjoint} only requires $\Wrec\mathbf D_{\state}$ to be symmetric: dense, trainable connectivity. \emph{The pair used in the paper.}\\[2pt]
E/I & $\bigl(\begin{smallmatrix}\mathbf I&0\\ 0&-\mathbf I\end{smallmatrix}\bigr)$ & ---
  & Eq.~\eqref{eq:reversibility} forces $W^{EE}=\mathbf I$ and $W^{II}=-\mathbf I$, which violates Dale's law.\\[2pt]
E/I & $\bigl(\begin{smallmatrix}\mathbf I&0\\ 2\mathbf I&-\mathbf I\end{smallmatrix}\bigr)$
  & $\bigl(\begin{smallmatrix}-2\mathbf I&\mathbf I\\ \mathbf I&0\end{smallmatrix}\bigr)$
  & Eq.~\eqref{eq:reversibility} gives $W^{EE}=W^{EI}+\mathbf I$ and $W^{II}=W^{EI}-\mathbf I$; Eq.~\eqref{eq:self_adjoint} further requires $W^{IE}$ and $W^{EE}$ symmetric. Compatible with Dale's law.\\
\bottomrule
\end{tabular}
\end{table}

\subsection{Locality of EL}
\label{app:el_locality}

We give EL the same two-integral form as the HEL theorem
(Eq.~\eqref{eq:hel_unified}), then read off spatial locality.

\textbf{Temporal locality.}
For a single parameter $\param_a$, Eq.~\eqref{eq:delta_el} reads
\begin{equation}
    \el_{\param_a}(t,\nudging)
    =
    S_a(-t)^{\!\top}\readmat\,
    \frac{\state^e(t,\nudging)-\state^e(t,0)}{\nudging},
    \qquad
    S_a(s):=\partial_{\param_a}F[\state(s),\params,\inp(s)],
    \label{eq:el_single_param}
\end{equation}
for $t\in[0,T]$. The state of the free echo, $\state^e(t,0)$, is the only quantity in
$\el_{\param_a}$ that is not directly available in either single phase. By
reversibility, $\state^e(t,0)=\invol\state(-t)$, so this term can be replaced
by an inference-phase quantity at no additional cost. Substituting and using
the change of variables $s=-t$ on the resulting inference contribution,
\begin{equation}
    \int_0^T \lim_{\nudging\to0}\el_{\param_a}(t,\nudging)\,\mathrm{d}t
    =
    \lim_{\nudging\to0}\frac{1}{\nudging}\!\left[
    \int_{0}^{T}\!\! S_a(-t)^{\!\top}\readmat\,\state^e(t,\nudging)\,\mathrm{d}t
    \;-\;
    \int_{-T}^{0}\!\! S_a(t)^{\!\top}\readmat\,\invol\state(t)\,\mathrm{d}t
    \right].
    \label{eq:el_unified}
\end{equation}
The first integral uses only echo-phase quantities; the second uses only
inference-phase quantities (the order of subtraction is opposite to
Eq.~\eqref{eq:hel_unified} because $\el$ and $\hel$ have opposite sign
conventions in their definitions). The structure mirrors
Eq.~\eqref{eq:hel_unified}: a single scalar accumulator integrates the local
integrand in real time, with one sign during inference and the opposite sign
during the echo.

\textbf{Spatial locality.}
Spatial locality is not automatic for an arbitrary parametrisation of $F$.
It holds when the vector field has an EL analogue of spatial sum-separability: each parameter $\param_a$ affects only a
local component $F_i$ through variables available at the endpoints of the
corresponding synapse or local compartment. Under this condition, each integrand in
Eq.~\eqref{eq:el_unified} reduces to a single product evaluated at neuron
$i$ — the local parameter sensitivity times the $i$-th component of
$\readmat\,\invol\state$ or $\readmat\,\state^e$. Equivalently, in the
original $[0,T]$ form,
\begin{equation}
    \el_{\param_a}(t,\nudging)
    =
    r_i(t)\,
    \frac{\partial F_i}{\partial \param_a}
    [\mathcal{I}_a(-t),\param_a],
    \qquad \mathbf{r}(t):=\readmat\contrdispl(t,\nudging),
    \label{eq:el_spatial_local_general}
\end{equation}
so the update for $\param_a$ uses only local activity and the local read echo
displacement. The next subsection verifies this condition for the model used
in our experiments.

\subsubsection{Application to the coRNN--Hopfield model}
\label{app:el_cornn_locality}

We now show explicitly that the EL estimator decomposes into synapse-local
factors for the coRNN--Hopfield vector field in
Eq.~\eqref{eq:cornn_hopfield_dynamics}. Write
$\mathbf{r}(t):=\readmat\contrdispl(t,\nudging)$ and denote by $r^q_i,r^p_i$
its position and momentum components. Only the momentum equation depends on the
trainable dynamics parameters, so the relevant read signal is the momentum
component $r^p_i$ at the postsynaptic neuron $i$. Direct differentiation gives
\begin{align}
    \el_{\Wrec_{ij}}(t,\nudging)
    &= r^p_i(t)\,\act(\statecomp_j(-t)),
    &
    \el_{\Vvel_{ij}}(t,\nudging)
    &= r^p_i(t)\,\act(\momcomp_j(-t)),
    \label{eq:cornn_el_recurrent_local}\\
    \el_{\Binp_{ik}}(t,\nudging)
    &= r^p_i(t)\,\inpcomp_k(-t),
    &
    \el_{\biascomp_i}(t,\nudging)
    &= r^p_i(t),
    \label{eq:cornn_el_input_bias_local}\\
    \el_{\posdecaycomp_i}(t,\nudging)
    &= -r^p_i(t)\,\statecomp_i(-t),
    &
    \el_{\dampveccomp_i}(t,\nudging)
    &= -r^p_i(t)\,\momcomp_i(-t).
    \label{eq:cornn_el_diag_local}
\end{align}
For a recurrent synapse $(i,j)$, the update therefore uses only the
postsynaptic read displacement $r^p_i$ and the presynaptic activity
$\act(\statecomp_j)$ or $\act(\momcomp_j)$. The input, bias, stiffness, and
damping terms are local to neuron $i$ and its incoming input channel. This proves
spatial locality for the given model in the same sense as the main text: no full
Jacobian, transposed weight, or global adjoint vector is required at a synapse.

The signs in Eqs.~\eqref{eq:cornn_el_recurrent_local}--\eqref{eq:cornn_el_diag_local}
follow the convention of Eq.~\eqref{eq:delta_el}. The implementation used in the
reported experiments writes the same contraction with the echo finite difference
as a signal and evaluates the factors on the inference trajectory; for example,
its recurrent terms are proportional to
$-\delta \statecomp_i\,\act(\statecomp_j)$ and
$-\delta \statecomp_i\,\act(\momcomp_j)$ under the canonical displacement 
$\readmat=\bigl(\begin{smallmatrix}0&\mathbf I\\ \mathbf I&0\end{smallmatrix}\bigr)$ convention, matching Eq.~\eqref{eq:delta_el} up to the fixed readout/sign convention. The two-integral form of
Eq.~\eqref{eq:el_unified} is the corresponding temporally local implementation.

\section{Homeostatic plasticity}
\label{app:homeostasis}

\subsection{Non-locality of the homeostatic gradient: linear example}
\label{app:homeo_nonlocal}

We illustrate that the exact homeostatic gradient requires weight transport by
working out the case $F(\state) = \Wrec\state,\; \readmat=I$ explicitly. Because $F$ is linear,
the Jacobian is constant, $\JacF = \Wrec$, and the self-adjointness residual
(Eq.~\eqref{eq:residual_E}) reduces to
\begin{equation}
    E \;=\; \readmat\,\Wrec - \Wrec^\top \readmat \;=\; \Wrec - \Wrec^\top.
    \label{eq:E_linear}
\end{equation}
The homeostatic penalty on $E$ is therefore $\|E\|_F^2 = \|\Wrec - \Wrec^\top\|_F^2$.
Differentiating with respect to a single weight entry $W_{kl}$:
\begin{equation}
    \frac{\partial}{\partial W_{kl}}\|\Wrec-\Wrec^\top\|_F^2
    \;=\;
    4\bigl(W_{kl} - W_{lk}\bigr).
    \label{eq:homeo_grad_nonlocal}
\end{equation}
This gradient is \emph{non-local}: computing the update for synapse $(k,l)$ requires the
reciprocal weight $W_{lk}$, which is not available at the endpoints of that synapse without an additional communication channel (weight transport).

\subsection{Residuals and homeostatic gradient for the coRNN--Hopfield network}
\label{app:cornn_residuals}

\paragraph{Notation.}
For the coRNN--Hopfield model we take the Hamiltonian conventions of
\S\ref{section:background}:
\begin{equation}
    \invol = \begin{bsmallmatrix} \mathbf I & 0 \\ 0 & -\mathbf I \end{bsmallmatrix},
    \qquad
    \readmat \;=\;
    \begin{bsmallmatrix} 0 & \mathbf I \\ \mathbf I & 0 \end{bsmallmatrix},
    \qquad
    \state = \begin{bsmallmatrix} \statecomp\\ \momcomp \end{bsmallmatrix},
    \label{eq:cornn_conventions}
\end{equation}
dropping the explicit time argument $t\in[-T,0]$ and input $\inp(t)$ when
unambiguous. Note that $\readmat$ is symmetric and involutory,
$\readmat^{-1}=\readmat$.

In vector form, Eq.~\eqref{eq:cornn_hopfield_dynamics} reads
\begin{equation}
F^q[\state,\params,\inp] = \momcomp,
\quad
F^p[\state,\params,\inp] =
    \Wrec\,\act(\statecomp) + \Vvel\,\act(\momcomp) + \Binp\,\inp + \bias
    - \mathrm{diag}(\posdecay)\,\statecomp - \mathrm{diag}(\dampvec)\,\momcomp,
    \label{eq:cornn_F_components}
\end{equation}
with $\act(\cdot)$ applied elementwise, $\state=(\statecomp,\momcomp)$ and
$F=(F^q,F^p)$.

With $\invol\state=(\statecomp,-\momcomp)$ and using the oddness of $\act$,
$\act(-\momcomp)=-\act(\momcomp)$ (elementwise),
\begin{equation}
F^q[\invol\state,\params,\inp] = -\momcomp,
\quad
    F^p[\invol\state,\params,\inp] =
    \Wrec\,\act(\statecomp) - \Vvel\,\act(\momcomp) + \Binp\,\inp + \bias
    - \mathrm{diag}(\posdecay)\,\statecomp + \mathrm{diag}(\dampvec)\,\momcomp .
    \label{eq:cornn_F_components_K}
\end{equation}

\paragraph{Jacobian.}
Differentiating \eqref{eq:cornn_F_components} w.r.t.\ $\state$ gives the block
Jacobian
\begin{equation}
    \JacF[\state,\params,\inp] =
    \begin{bsmallmatrix} 0 & \mathbf I \\ J^{pq}(\statecomp) & J^{pp}(\momcomp) \end{bsmallmatrix},
    \qquad
    J^{pq}(\statecomp) := \Wrec\, D_{\statecomp} - \mathrm{diag}(\posdecay),
    \qquad
    J^{pp}(\momcomp) := \Vvel\, D_{\momcomp} - \mathrm{diag}(\dampvec),
    \label{eq:cornn_jac_block}
\end{equation}
where $D_{\statecomp}:=\mathrm{diag}(\act'(\statecomp))$ (and likewise
$D_{\momcomp}$).

Condition~(i) and Eq.~\eqref{eq:residual_E} require the Jacobian
\emph{evaluated at} the involuted state, $\JacF[\invol\state,\params,\inp]$,
which is obtained by substituting $\momcomp\mapsto-\momcomp$ in
Eq.~\eqref{eq:cornn_jac_block} --- \emph{not} by differentiating
Eq.~\eqref{eq:cornn_F_components_K}, whose derivative is the chain-rule product
$\partial_{\state}\bigl\{F[\invol\state]\bigr\}=\JacF[\invol\state]\,\invol$.
Since $J^{pq}$ is independent of $\momcomp$, and since $\act'$ is \emph{even}
($\act'=\mathrm{sech}^2$ for $\act=\tanh$) so that
$D_{-\momcomp}=D_{\momcomp}$, we get the simple identity
\begin{equation}
    \JacF[\invol\state,\params,\inp] \;=\; \JacF[\state,\params,\inp]
    \;=:\; \JacF .
    \label{eq:cornn_jac_K_invariant}
\end{equation}
For this model, condition~(i) therefore reduces to the statement that
$\readmat\,\JacF$ is symmetric.

\paragraph{Reversibility residual.}
Noting that $\invol F[\state]=(F^q[\state],\,-F^p[\state])$,
Eq.~\eqref{eq:residual_R} reads blockwise
\begin{equation}
\begin{aligned}
R^q & = F^q[\invol\state] + F^q[\state], \\
R^p & = F^p[\invol\state] - F^p[\state].
\end{aligned}
\label{eq:cornn_Rp}
\end{equation}
Using \eqref{eq:cornn_F_components} and \eqref{eq:cornn_F_components_K},
$R^q=-\momcomp+\momcomp=0$ and
$R^p=-2\,\Vvel\,\act(\momcomp)+2\,\mathrm{diag}(\dampvec)\,\momcomp$, so
\begin{equation}
    R[\state,\params] = \begin{pmatrix} 0 \\ 2\Phi \end{pmatrix},
    \qquad
    \|R[\state,\params]\|_F^2 = 4\,\Phi^{\!\top}\Phi ,
    \qquad
    \Phi := \mathrm{diag}(\dampvec)\,\momcomp - \Vvel\,\act(\momcomp).
    \label{eq:cornn_R_norm}
\end{equation}
Only the coRNN-specific dissipative terms $\Vvel$ and $\dampvec$ break
reversibility: $\Binp$, $\bias$ and $\posdecay$ cancel exactly, and setting
$\Vvel=0,\dampvec=0$ recovers $R=0$.

\paragraph{Self-adjoint residual.}
Using Eq.~\eqref{eq:cornn_jac_K_invariant},
\begin{equation}
    \readmat\,\JacF[\invol\state,\params,\inp] =
    \begin{pmatrix} J^{pq} & J^{pp} \\ 0 & \mathbf I \end{pmatrix},
    \qquad
    \JacF[\state,\params,\inp]^{\!\top}\readmat =
    \begin{pmatrix} (J^{pq})^{\!\top} & 0 \\ (J^{pp})^{\!\top} & \mathbf I \end{pmatrix},
    \label{eq:cornn_block_products}
\end{equation}
so that Eq.~\eqref{eq:residual_E} becomes
\begin{equation}
    E[\state,\params] =
    \begin{pmatrix} \Psi & J^{pp} \\ -(J^{pp})^{\!\top} & 0\end{pmatrix},
    \qquad
    \Psi := J^{pq} - (J^{pq})^{\!\top}
    = \Wrec D_{\statecomp} - D_{\statecomp}\Wrec^{\!\top},
    \label{eq:cornn_E_block}
\end{equation}
with entries
$\Psi_{ij}=\Wrec_{ij}\act'(\statecomp_j)-\Wrec_{ji}\act'(\statecomp_i)$, i.e.\
$\Psi^{\!\top}=-\Psi$. The Frobenius norm decomposes block-by-block as
\begin{equation}
    \|E[\state,\params]\|_F^2 = \|\Psi\|_F^2 + 2\,\|J^{pp}\|_F^2
    = \bigl\|\Wrec D_{\statecomp}-D_{\statecomp}\Wrec^{\!\top}\bigr\|_F^2
    + 2\,\bigl\|\Vvel D_{\momcomp}-\mathrm{diag}(\dampvec)\bigr\|_F^2 .
    \label{eq:cornn_E_norm}
\end{equation}
Equivalently, $E=0$ iff $J^{pq}$ is symmetric and $J^{pp}=0$: unlike $R$, which
by Eq.~\eqref{eq:cornn_R_norm} constrains only $(\Vvel,\dampvec)$, the residual
$E$ constrains the recurrent block as well.

\textbf{What $E=0$ requires.}
Since $\act'>0$, the condition $J^{pp}=0$ at every visited momentum forces
$\Vvel_{kl}=0$ for $k\neq l$ and $\Vvel_{kk}\act'(\momcomp_k)=\dampveccomp_k$;
as soon as $\momcomp_k$ varies along the trajectory this gives $\Vvel=0$ and
$\dampvec=0$, hence $\Phi=0$ and $R=0$: driving $E$ to zero also restores
reversibility. The condition $\Psi=0$ is a symmetry of the Jacobian block
$J^{pq}=\partial\dot{\momcomp}/\partial\statecomp$, not of the weights:
$\Wrec_{kl}\act'(\statecomp_l)=\Wrec_{lk}\act'(\statecomp_k)$. It reduces to
$\Wrec=\Wrec^{\!\top}$ in the linear regime $\act'\approx1$, but for a symmetric
$\Wrec$ it holds only where connected neurons share the same gain. Holding it
at every state of a trajectory requires, for each connected pair, the gain ratio
$\act'(\statecomp_l(t))/\act'(\statecomp_k(t))=\Wrec_{lk}/\Wrec_{kl}$ to stay
constant in time; the homeostatic loss therefore enforces condition~(i)
approximately, to the extent the task allows, echoing the role of Jacobian
symmetry in Equilibrium Propagation without symmetric
weights~\citep{laborieuxImprovingEquilibriumPropagation2024}.
Penalising $\|E\|_F^2$ alone should therefore enforce both conditions (since
driving $E\to0$ also restores reversibility), whereas penalising $\|R\|_F^2$
alone leaves the asymmetry of $\Wrec$ unconstrained;
Section~\ref{subsec:results_homeostasis} tests this prediction.

\paragraph{Homeostatic gradient: $\Binp$, $\bias$, $\posdecay$ (enter neither residual).}
$\Binp$ and $\bias$ do not appear in $\JacF$ and cancel in $R$
(Eq.~\eqref{eq:cornn_Rp}). The position decay $\posdecay$ likewise cancels in
$R$, and enters $E$ only through $\mathrm{diag}(\posdecay)$ in $J^{pq}$, which
being symmetric drops out of $\Psi$. Hence
\begin{equation}
    \boxed{\;\homeo_{\Binp}(t) = 0,
    \quad
    \homeo_{\bias}(t) = 0,
    \quad
    \homeo_{\posdecay}(t) = 0\;}
    \label{eq:cornn_homeo_Bb}
\end{equation}
Only $(\Wrec,\Vvel,\dampvec)$ are driven by $\Loss_{\mathrm{homeo}}$.
Throughout, $\homeo$ is the partial derivative of Eq.~\eqref{eq:homeo_grad}
(states held fixed); a homeostatic step changes $\param$ by
$-\eta\,\homeocoef\int_{-T}^{0}\homeo_{\param}(t)\,\mathrm{d}t$, with $\eta$ the
learning rate.

\paragraph{Homeostatic gradient: $\Wrec$ (enters only $E$).}
Only $\Psi$ depends on $\Wrec$, so only $\|\Psi\|_F^2$ in
Eq.~\eqref{eq:cornn_E_norm} contributes. Entrywise,
\begin{equation}
    \frac{\partial \Psi_{ij}}{\partial \Wrec_{kl}}
    = \act'(\statecomp_l)\bigl(\delta_{ik}\delta_{jl}-\delta_{il}\delta_{jk}\bigr),
    \label{eq:dPsi_dW}
\end{equation}
where the common prefactor $\act'(\statecomp_l)$ arises because the first term
of $\Psi_{ij}$ contributes only at $j=l$ and the second only at $i=l$. Using
antisymmetry $\Psi_{lk}=-\Psi_{kl}$,
\begin{equation}
    \frac{\partial \|\Psi\|_F^2}{\partial \Wrec_{kl}}
    = \sum_{ij} 2 \Psi_{ij}\,\frac{\partial \Psi_{ij}}{\partial \Wrec_{kl}}
    = 2\act'(\statecomp_l)\bigl(\Psi_{kl}-\Psi_{lk}\bigr)
    = 4\,\act'(\statecomp_l)\,\Psi_{kl},
\end{equation}
hence
\begin{equation}
    \boxed{\;\homeo_{\Wrec_{kl}}(t)
    = 4\,\act'(\statecomp_l(t))\Bigl[\Wrec_{kl}\,\act'(\statecomp_l(t))
    - \Wrec_{lk}\,\act'(\statecomp_k(t))\Bigr]\;}
    \label{eq:cornn_dE_dW}
\end{equation}
This is the antisymmetric, pair-local form: it involves
only $\Wrec_{kl},\Wrec_{lk}$ and the two endpoint gains, and it makes explicit
the weight-transport requirement discussed in
Appendix~\ref{app:homeo_nonlocal}, to which it reduces for $\act'\equiv1$.

\paragraph{Homeostatic gradient: $\Vvel$ and $\dampvec$ (enter both $R$ and $E$).}
\emph{Via $R$.} Entrywise
$\Phi_i=\dampveccomp_i\momcomp_i-\sum_j\Vvel_{ij}\act(\momcomp_j)$ and
$\|R\|_F^2=4\sum_i\Phi_i^2$. Since
$\partial\Phi_i/\partial\Vvel_{kl}=-\act(\momcomp_l)\,\delta_{ik}$ and
$\partial\Phi_i/\partial\dampveccomp_k=\momcomp_k\,\delta_{ik}$,
\begin{equation}
    \frac{\partial \|R\|_F^2}{\partial \Vvel_{kl}}
    = -8\,\act(\momcomp_l)\,\Phi_k,
    \qquad
    \frac{\partial \|R\|_F^2}{\partial \dampveccomp_k} = 8\,\Phi_k\,\momcomp_k.
    \label{eq:cornn_dR_dV}
\end{equation}
\emph{Via $E$.} Entrywise
$J^{pp}_{ij}=\Vvel_{ij}\act'(\momcomp_j)-\dampveccomp_i\delta_{ij}$ enters
$2\|J^{pp}\|_F^2$ directly (not symmetrised, as $J^{pp}$ need not be
symmetric). Since
$\partial J^{pp}_{ij}/\partial\Vvel_{kl}=\act'(\momcomp_l)\,\delta_{ik}\delta_{jl}$
and $\partial J^{pp}_{ij}/\partial\dampveccomp_k=-\delta_{ik}\delta_{jk}$,
\begin{equation}
    \frac{\partial \bigl(2\|J^{pp}\|_F^2\bigr)}{\partial \Vvel_{kl}}
    = 4\,J^{pp}_{kl}\,\act'(\momcomp_l),
    \qquad
    \frac{\partial \bigl(2\|J^{pp}\|_F^2\bigr)}{\partial \dampveccomp_k}
    = -4\,J^{pp}_{kk}.
    \label{eq:cornn_dE_dV}
\end{equation}
Adding the two contributions and substituting
$J^{pp}_{kl}=\Vvel_{kl}\act'(\momcomp_l)-\dampveccomp_k\delta_{kl}$ gives
\begin{equation}
    \boxed{\;
    \homeo_{\Vvel_{kl}}(t)=-8\,\act(\momcomp_l)\,\Phi_k
    +4\,\act'(\momcomp_l)\bigl(\Vvel_{kl}\act'(\momcomp_l)-\dampveccomp_k\delta_{kl}\bigr),
    \;}
    \label{eq:cornn_homeo_V}
\end{equation}
\begin{equation}
    \boxed{\;
    \homeo_{\dampveccomp_k}(t)=8\,\momcomp_k\,\Phi_k
    -4\bigl(\Vvel_{kk}\act'(\momcomp_k)-\dampveccomp_k\bigr),
    \;}
    \label{eq:cornn_homeo_alpha}
\end{equation}
with $\Phi_k=\dampveccomp_k\momcomp_k-\sum_j\Vvel_{kj}\act(\momcomp_j)$ and all states evaluated at time $t$. In Eq.~\eqref{eq:cornn_homeo_V} the
$\delta_{kl}$ term may be written with either $\act'(\momcomp_k)$ or
$\act'(\momcomp_l)$, since the two coincide when $k=l$.
\section{Time and memory complexity}
\label{app:complexity}

We derive the time and memory cost per training sequence of EL, with and
without the homeostatic loss of Eq.~\eqref{eq:homeo_loss}, and compare it with
BPTT and RTRL; Table~\ref{tab:complexity} summarises the result.

\paragraph{Notation.} We consider $n$ neurons, hence $\mathcal{O}(n^2)$ parameters (dominated by the
two dense $n\times n$ matrices $\Wrec$ and $\Vvel$); $N_T$ time steps;
$N_h\le N_T$ points at which the residual is evaluated ($N_h=16$ in our runs,
Appendix~\ref{subsec:appendix_results2}). The inference cost is the same as
for a normal RNN and is reported in the first row of
Table~\ref{tab:complexity}. The following rows are the \emph{additional cost
of learning}; the last two are increments on the EL row and are two
implementations of the \emph{same} gradient. Every learning row additionally
holds the $\mathcal{O}(n^2)$ parameter update.

\paragraph{BPTT, RTRL, HEL and EL.}
Each method integrates some \emph{auxiliary dynamics} on top of inference:
BPTT the adjoint equation, backward at $\mathcal{O}(n^2)$ per step, its
$\mathcal{O}(N_T n)$ memory being the activation trajectory it must revisit;
RTRL the sensitivity $\partial\state(t)/\partial\params$, $\mathcal{O}(n^3)$
entries transported across time at $\mathcal{O}(n^2)$ per column, hence
$\mathcal{O}(n^4)$ per step; HEL and EL the echo phase, the \emph{same}
dynamics as the inference, integrated forward, the gradient accumulated in one
scalar per synapse (Eq.~\eqref{eq:single_accumulator}).

\paragraph{Homeostatic term.}
The homeostatic term
has \emph{no} auxiliary dynamics at all: it reads states off the trajectory EL
already runs, so its entire cost is the gradient assembly.
The homeostatic gradient of Eq.~\eqref{eq:homeo_grad} holds the states
$\{\state(t)\}_t$ fixed, differentiating only the \emph{explicit}
dependence of the residuals on $\params$. The total derivative would instead
propagate through the states, i.e.\ a BPTT computation, costing the
homeostatic \emph{plus} the BPTT row of Table~\ref{tab:complexity}.

The closed forms of Appendix~\ref{app:cornn_residuals} make the cost of the
homeostatic term explicit. Every entry of
Eqs.~\eqref{eq:cornn_homeo_Bb}--\eqref{eq:cornn_homeo_alpha} is
$\mathcal{O}(1)$ to evaluate once $\act'(\statecomp)$, $\act'(\momcomp)$ and
the single matrix--vector product
$\Phi=\mathrm{diag}(\dampvec)\momcomp-\Vvel\act(\momcomp)$ are available,
and $\Phi$ is already computed by the dynamics themselves at that time
step, the other two in $\mathcal{O}(n)$. No Jacobian
is ever materialised and no quantity is carried across time: the update at
time $t$ reads only the state at time $t$. The homeostatic term therefore
costs, \emph{in time}, $\mathcal{O}(n^2)$ per evaluated time point and hence
$\mathcal{O}(N_h n^2)$ per trajectory. Consequently, adding the homeostatic loss
does not change the complexity of the algorithm it is combined with (EL): it
adds a $N_h/N_T$ fraction of the inference cost to EL, and EL in turn costs
exactly what HEL costs.

For an arbitrary $F$ under generic autodiff, the advantage shrinks and the
cost moves towards RTRL: materialising the $2n\times 2n$ Jacobian costs
$\mathcal{O}(n^3)$ per sampled state, $\mathcal{O}(N_h n^3)$ in total, while
the residual norm and the backward sweep from it to the weights add only a
constant factor.

\begin{table}[ht]
\centering
\caption{Time and memory complexity of EL, and comparison with BPTT and RTRL.}
\label{tab:complexity}
\begin{tabular}{@{}lll@{}}
\toprule
 & time & auxiliary memory \\
\midrule
Inference (no learning) & $\mathcal{O}(N_T n^2)$ & $\mathcal{O}(n)$ \\
\midrule
\multicolumn{3}{@{}l}{\emph{Additional cost of learning:}} \\
BPTT & $\mathcal{O}(N_T n^2)$ & $\mathcal{O}(N_T n)$ \\
RTRL & $\mathcal{O}(N_T n^4)$ & $\mathcal{O}(n^3)$ \\
HEL (\S\ref{subsec:hopfield_hamiltonian}--\ref{subsec:sum_sep})
  & $\mathcal{O}(N_T n^2)$ & $\mathcal{O}(N_T (d_u + d_y) + n)^{\dagger}$ \\
EL (\S\ref{subsec:echo_learning})
  & $\mathcal{O}(N_T n^2)$ & $\mathcal{O}(N_T (d_u + d_y) + n)^{\dagger}$ \\
\quad + homeo, closed form (\S\ref{subsec:homeostasis})
  & $\mathcal{O}(N_h n^2)$ & --- \\
\quad + homeo, autodiff & $\mathcal{O}(N_h n^3)$ & --- \\
\bottomrule
\end{tabular}

\vspace{2pt}
{\footnotesize $^{\dagger}$ The input/target replay buffer for re-presenting
the reversed inputs during the echo phase; unlike BPTT's
$\mathcal{O}(N_T n)$ activation store it does not grow with $n$, which matters
for the brain, where sensory and motor neurons are far fewer than the rest
(Section~\ref{section:discussion}).}
\end{table}
\section{Details of the experiments}
\label{sec:appendix_experiments}

All experiments were run on either a single RTX Pro 6000 with 96GB RAM or an
NVIDIA A100 with 80GB RAM.

\subsection{Dense Hamiltonian RNN matches BPTT via contrastive Hebbian learning}
\label{subsec:appendix_results1}

\textbf{Training procedure.}
Networks were trained using the Adam optimizer with $\beta_2 = 0.99$. All
experiments used a one-cycle cosine learning rate schedule with 10\% warmup on Heidelberg Digits and 5\% warmup on Copy-Paste.
Learning rates were selected via grid search over $\{0.1, 0.08, 0.05, 0.025,
0.01, 0.008, 0.005, 0.0025, 0.001, 0.0008, 0.0005, 0.00025, 0.0001\}$ using a
held-out seed.

For HEL, the nudging amplitude $\nudging$ was treated as a hyperparameter and
selected jointly with the learning rate. Gradient cosine similarity analysis
confirmed that the selected $\nudging$ values yielded near-perfect alignment
with BPTT gradients throughout training.

\textbf{Baseline methods.}

We compared HEL against three baseline training algorithms:

\textbf{Backpropagation through time (BPTT).} The standard algorithm for
training recurrent networks, which computes exact gradients by unrolling the
network dynamics and propagating errors backward through all time steps. BPTT
served as the gold-standard reference for both task performance and gradient
accuracy.

\textbf{Truncated BPTT.} Gradients were propagated backward for only 1 time step, approximating the full temporal gradient. This baseline tests whether
tasks can be solved without long-range credit assignment.

\textbf{E-prop.} An eligibility trace--based learning rule that maintains a
running estimate of the gradient using only forward-in-time computations.
We implemented e-prop with symmetric feedback: errors are propagated through the transpose of the linear readout weights, as in all other training methods.

All methods used identical network architectures, initialization schemes, and
optimizer settings. Only learning rates (and for HEL, nudging amplitude) were
tuned independently for each method.

\textbf{Gradient analysis}

To quantify gradient accuracy, we computed the cosine similarity between weight
updates produced by each method and those computed by BPTT:
\begin{equation}
\text{cos} = \frac{\Delta W_{\text{algo}} \cdot \Delta W_{\text{BPTT}}}{\|\Delta W_{\text{algo}}\| \, \|\Delta W_{\text{BPTT}}\|}
\label{eq:cos_similarity}
\end{equation}
where $\Delta W$ denotes the vectorized weight update. Gradients were computed
on 10 randomly sampled batches at epochs 0, 25, and 49 (or the final epoch),
averaged across 5 independently trained models per method. Error bars represent
s.e.m.\ across models.

\textbf{Heidelberg Digits}

The Heidelberg Spiking Digits dataset consists of 10,000 audio recordings of
spoken digits (0--9) in German and English, totaling 20 classes. Audio was
preprocessed into 80-channel mel-spectrograms and normalized to the range $[0,
1]$. No data augmentation was applied.

We used a single-layer Hamiltonian RNN with 64 hidden units (12,245 total
parameters) followed by a linear readout. Recurrent weights were initialized as
positive semi-definite matrices with eigenvalues uniformly sampled from $[0.5,
1.0]$. Biases were initialized to zero.

Networks were trained for 50 epochs with batch size 256. For HEL, we used
nudging amplitude $\nudging = 20$. Final test accuracy was evaluated over 5
random seeds (0--4); reported values are mean $\pm$ s.e.m.

\textbf{Copy-Paste}

The Copy-Paste task requires the network to store a pattern of 3-bit inputs
presented at the beginning of a trial and reproduce it after a variable delay.
We used pattern length 5 with padding length 4, resulting in sequences that
require credit assignment across approximately 400 time steps.

We used a single-layer Hamiltonian RNN with 128 hidden units (17,552 total
parameters). Training proceeded for 50 epochs with batch size 32 on a dataset of
10,000 training sequences, 200 validation sequences, and 200 test sequences. For
HEL, we used nudging amplitude $\nudging = 10$.

\textbf{Statistical analysis}

All experiments were repeated with 5 independent random seeds controlling weight
initialization and data shuffling. Performance metrics (accuracy, loss) are
reported as mean $\pm$ s.e.m.\ across seeds. Learning curves show the mean with
shaded regions indicating s.e.m.

\subsection{Homeostatic plasticity restores gradient correctness beyond the Hamiltonian regime}
\label{subsec:appendix_results2}

\textbf{Dataset and architecture.}
All homeostasis experiments used the Heidelberg Digits mel-spectrogram setup
described above, with 20 input channels and 20 output classes. The recurrent
core was the coRNN--Hopfield model of Eq.~\eqref{eq:cornn_hopfield_dynamics}
with 64 hidden oscillators and integration step $\Delta t=0.05$, followed by a
linear readout from the position variables.

\textbf{Initial deviation from the EL-exact manifold.}
For each seed, we first sampled unconstrained parameters
$(\Wrec_{\rm rand},\Vvel_{\rm rand},\dampvec_{\rm rand})$ with the same
initialiser as the recurrent model. We then formed the projected parameters
$\Wrec_{\rm proj}=(\Wrec_{\rm rand}+\Wrec_{\rm rand}^{\!\top})/2$,
$\Vvel_{\rm proj}=0$, and $\dampvec_{\rm proj}=0$. The deviation parameter
$\dev$ used in Fig.~\ref{fig:el_alignment} interpolates between these two
points:
\[
    \params_0(\dev)
    = (1-\dev)\,\params_{\rm proj} + \dev\,\params_{\rm rand},
    \qquad
    \dev\in\{0,0.25,0.50,0.75,1\}.
\]
The input weights, biases, position decay, and readout were initialised in the
same way for EL, EL+homeostasis, and BPTT at a fixed seed.

\textbf{EL and homeostasis hyperparameters.}
For EL, we used the symmetric two-echo estimator
(App.~\ref{sec:appendix_hel_two_run}) with nudging amplitude
$\nudging=10$.

For EL+homeostasis, the reported runs used the exact residual gradient from
Eq.~\eqref{eq:homeo_grad}, but not the full time integral written in the Methods:
we subsampled time points along the inference trajectory. At each optimisation
step we sampled $B_h=4$ trajectories from the minibatch and $N_h=16$ time points
per selected trajectory, detached those states, materialised the full Jacobian
at each sampled state, and differentiated the instantaneous residual
$\|R\|^2+\|E\|^2$ by autodiff. This stochastic-in-time estimator was chosen to
match the local picture we ultimately want: brief perturbations applied to the
state at a few moments during inference, rather than a separate homeostatic
backward pass through the whole trajectory. 

\textbf{Training protocol.}
All methods were trained for 50 epochs with Adam ($\beta_2=0.99$), learning
rate $0.01$, batch size 256, and a warmup-cosine schedule with 10\% warmup and
final learning rate $0.02$ times the peak rate. We used seeds
$\{42,43,44\}$ for all homeostasis figures. Gradient alignment to BPTT was
logged every five epochs on the same fixed minibatch. The ablation runs in
Fig.~\ref{fig:el_training} used the same recipe at $\dev=0.50$ and set either
the $R$ or $E$ residual weight to zero in $\Loss_{\mathrm{homeo}}$.

\end{document}